\documentclass[12pt]{article}

\usepackage[margin=1in]{geometry}
\usepackage[T1]{fontenc}
\usepackage{lmodern}
\input{glyphtounicode}
\usepackage{microtype}
\usepackage{setspace}
\usepackage{amsmath,amssymb}
\usepackage{array,booktabs,longtable,tabularx}
\usepackage{graphicx}
\usepackage{pdflscape}
\newenvironment{ratiotablepage}
  {\newgeometry{hmargin=0.6in,vmargin=1in}\begin{landscape}}
  {\end{landscape}\restoregeometry}
\newenvironment{checkpointtablepage}
  {\newgeometry{hmargin=1in,vmargin=0.6in}\begin{landscape}}
  {\end{landscape}\restoregeometry}

\usepackage[authoryear,round]{natbib}
\PassOptionsToPackage{hyphens}{url}
\usepackage{url}
\usepackage[hidelinks]{hyperref}
\usepackage{epigraph}

\title{Scaling Past Memorization}
\author{%
  Bradford Levy\thanks{%
    Bradford~Levy, University of Chicago Booth School of Business, \href{mailto:bradford.levy@chicagobooth.edu}{bradford.levy@chicagobooth.edu}. Humzah~Merchant, Brown University Department of Computer Science, \href{mailto:humzah_merchant@brown.edu}{humzah\_merchant@brown.edu}. The authors acknoledge generous financial support from the University of Chicago Booth School of Business, the Center for Applied AI, and the Chookaszian Accounting Research Center.
  }
  \and
  Humzah Merchant\footnotemark[1]
}
\date{}

\begin{document}
\pagenumbering{gobble}

\maketitle

\begin{abstract}
A burgeoning literature highlights that AI models exhibit look-ahead bias when evaluated on tasks involving information prior to their knowledge cutoffs. However, this literature largely examines models developed under a scaling paradigm different from that used for modern models. We explore whether this concern is still relevant under the current model development regime. Using a controlled experiment and an observational study of more than 160 model checkpoints, we find that the answer is nuanced. Specifically, scaling training data size for a fixed model capacity attenuates memorization but does so comparatively slowly such that memorization is not fully diminished even at extreme ratios of data to model capacity. Consequently, content or themes that appear repeatedly---such as macro trends, major events, or headline financial results---are very likely to be memorized by models. 
\end{abstract}
\vfill
\newpage
\pagenumbering{arabic}

\begin{singlespacing}
    \setlength{\epigraphwidth}{0.8\textwidth}
    \epigraph{[I]f you look at it very naively we're not that far from running out of data. So it's like we just don't have the data to continue the scaling curves. [...] I personally think it's very unlikely that the scaling laws will just stop.}{Dario Amodei \citeyearpar{amodei2023scaling}}
\end{singlespacing}
\doublespacing

\section{Introduction}

A central goal in social science is drawing unbiased estimates related to the research question at hand. Along these lines, as AI use and capabilities have exploded in recent years, a literature documenting the existence of informational look-ahead bias in AI models---vis-à-vis memorization of historical facts---and solutions to address it has emerged \citep[see, e.g.,][]{sarkar2025lookahead,he2026chronologically}. While this literature has been constructive in highlighting the problem, the evidence is largely based on models developed and deployed under a set of principles which differ from those used today. In this paper, we note that the regime has changed and systematically examine the extent to which look-ahead bias arising from memorization is still material through two lines of inquiry: controlled experimentation and observational study.

Look-ahead bias manifests when estimates of a quantity of interest such as forecasting accuracy differ from realized out-of-sample performance. Notably, this could occur when a given technology---such as an LLM---is evaluated on a sample during which the technology did not exist and thus the equilibrium was based on the availability of a different set of technologies. For example, if LLMs are a shock to information processing costs, then bias is likely to manifest in any test based on historical data prior to the development of LLMs. While this is potentially a problem, this study focuses on \textit{informational} look-ahead bias.

Informational look-ahead bias manifests when the model has access to data which was unavailable to a decision maker at the time a decision was made. For example, \citet{sarkar2025lookahead} show that when Llama 2 is asked about a firm's primary risk factors as of 2019, it readily highlights the COVID pandemic---information which was arguably unavailable in 2019. To address this, a variety of studies have trained models with historical knowledge cutoffs, e.g., using only data known to be available as of 1930 \citep{levine2026talkie}. While this plausibly addresses the informational look-ahead bias, these models lag behind the frontier by a significant margin, therefore limiting the insight they can provide into the utility of more capable models. In contrast to prior work, our study asks whether such bias still exists under the current model development paradigm, and, if so, how large it is.

To understand why look-ahead bias may have shrunk towards zero in modern models, it is helpful to recognize how model deployment and use have evolved over the past two years. Much of the look-ahead bias literature studies models such as GPT-3.5, GPT-4, and GPT-4o which were largely used via chat interfaces without access to tools such as the ability to search the web. For example, the initial releases of GPT-3.5 and GPT-4 did not support tool calling. As such, it was useful for these models to have some knowledge of historical events when interacting with users. Notably, this meant implicitly allocating some portion of models' finite capacity to the storage of time-dependent factoids---capacity that could otherwise be allocated to more general capabilities.

In the time since these models were released, deployment practices have changed such that models are almost always run in a ``harness'' providing access to web search and other tools. As a result, imbuing models with knowledge of time-dependent factoids has become increasingly irrelevant since the models have access to traditional information retrieval tools at runtime. Instead, model capacity is allocated to general capabilities such as understanding when and how to use tools---or even more generally, how to read instructions for a previously unseen tool and use it correctly. This is akin to how a good researcher understands how to conduct research at a high level such that they can generalize to any specific research question at hand.

Related to the trend towards developing models with generalizable capabilities which can be used at runtime to answer user queries, there have been two major shifts in model development since the emergence of the look-ahead bias literature: training models (i) on increasingly large volumes of data relative to model size and (ii) to spend compute at inference time prior to arriving at an answer, i.e., ``reasoning'' models. The first shift relates to ``scaling laws,'' i.e., how model performance changes as the intensity of core features of model development is increased. 

Perhaps the most influential scaling law result is that the performance of a language model increases monotonically as pre-training compute is increased \citep{kaplan2020scaling} and thus a tradeoff exists between training a larger model on fewer tokens and training a smaller model on more tokens. Studying this tradeoff using a larger sample than the one used by \citet{kaplan2020scaling}, \citet{hoffmann2022compute} showed that the ``compute optimal'' allocation of data to model size was roughly 20 tokens per parameter, e.g., if an LLM has 1B parameters then training it on 20B tokens of text will lead to highest performance across all other models one could train using the same compute budget. 

This led to the proliferation of models trained on the order of 20 tokens per parameter \citep[see, e.g.,][]{llama2024herd}. Further work on scaling AI models noted that the model life-cycle extends beyond pre-training compute since using the model for inference after training requires additional compute. \citet{sardana2024beyond} show that once inference compute is accounted for, it is optimal to pre-train a smaller model on more data---since the smaller model requires less compute at inference time---up to tokens per parameter ratios of 1,000 or more. 

Since the advent of GPT-3---the precursor to the original ChatGPT model---models have been trained on increasing volumes of data: from 2 tokens per parameter for GPT-3 to roughly 20 for GPT-4 to well over 1,000 for modern models (Figure~\ref{fig:training-tokens-and-reuters-accuracy-min10}, panel~(a)). Since model size is fixed, i.e., this is the ratio of data per parameter, it begs the question of whether conclusions drawn based on studying models from the GPT-4 era \citep[see, e.g.,][]{sarkar2025lookahead,lopezlira2025memorization,levy2026caution} are still valid today when models are trained on orders of magnitude more data per parameter (see, e.g., Figure~\ref{fig:training-tokens-and-reuters-accuracy-min10}, panel~(b), which suggests memorization is decreasing with pre-training scaling).

Related to scaling, the second shift has been the scaling of compute at inference time through what are known as reasoning models. Reasoning models are formally trained to emit a string of tokens, i.e., a ``chain-of-thought,'' prior to arriving at their final output. This ability to emit a string of tokens which serves as a sort of temporary memory enables the model to solve tasks such as lengthy numerical calculations that the standard transformer architecture alone could not solve directly. 

The reasoning behavior is achieved in part through substantial reinforcement learning training. During this training, samples from the model are drawn at non-zero temperature. As such, reasoning models generally do not support temperature zero sampling since this would be off-policy from how they are trained. This is a significant departure from prior work on look-ahead bias which generally draws samples at temperature zero---which simply selects the most likely token as the continuation token. 

We begin by exploring memorization through a controlled experiment. Following the empirical design of \citet{wei2026hubble}, we study LLMs trained from scratch on a controlled corpus of text. Here, treatment is the timing and frequency with which a model was exposed to specific pieces of content during training. Since timing and exposure are randomized, this design allows us to identify how memorization varies with factors such as training tokens per parameter, the number of exposures, the lag since last exposure, or sampling temperature.

The results reveal a nuanced view of memorization. For example, for both 1B- and 8B-parameter models, memorization of content seen \textit{only once} during pre-training decays to near zero (Figure~\ref{fig:memorization-probability-decay}). However, this effect is highly dependent on exposure timing and frequency. To understand how key factors of the training process affect memorization at larger scales than we study, we follow prior literature and fit a scaling law to the data from the experiment, thereby allowing us to quantify expected effects.

The scaling law suggests that the main contributor to memorization is exposure count. Specifically, doubling exposure count increases the probability gain---defined as how much exposure to a piece of content raises the average probability assigned to the correct next token---by 38.3\%. In contrast, doubling model size increases the probability gain by roughly 20\% while doubling either training data volume or the lag since a model was last exposed to a piece of content decreases the gain by around 11\%. Given the comparatively slow decay of memorization as a function of training data volume, it is likely that frequently occurring content such as macroeconomic news or headline firm financial results will still be memorized by even modern models trained on hundreds or thousands of tokens per parameter.

While our experiment sheds light on how and when memorization may manifest in AI models, it is comparatively limited in the sense that models from frontier labs generally have at least ten times as many active parameters and are trained on 10 to 50 times as much data. In our second line of inquiry, we conduct an observational study of more than 160 open-weight models from OpenAI, Google, DeepSeek, Qwen, Allen Institute for AI (Ai2), and others. These provide a much broader support of model sizes and training data volumes than our experiment---up to trillions of parameters and tens of trillions of tokens.

Although the observational study has a broader support, it comes at the cost of identifiability. Specifically, for nearly all models the timing and frequency with which a model was exposed to a piece of content are unknown.\footnote{One exception to this is the OLMo series of models from Ai2 which are not only open-weight but also open data. For a subset of OLMo models, Ai2 makes available enough information on the training process that we can reconstruct training exposure. In untabulated results, we find that the effects of timing and frequency are in line with the experimental results.} We primarily address this identification challenge through two approaches. 

First, we focus the study on pieces of content for which we have a high-quality timestamp indicating when it was released. This allows us to examine how the models' predictions change for pieces of content released before and after each model's knowledge cutoff. While this does not ensure that pre-period content was in a model's training data, it does ensure that post-period content was not. Second, we identify content that is likely to be in the model's training data by comparing it to content in Common Crawl---which is acommon source for pre-training data---and focus our study on this content.

In our first set of tests, we consider content from the Refinitiv news dataset: firm press releases and Reuters news articles. We measure each model's accuracy at predicting the next token over (i) all text in the content, (ii) numeric content only, and (iii) only the least significant token (1LST), defined as the final eligible numeric token of each numeral. The 1LST variant is motivated by the fact that the leading digits of a firm's revenue may be sticky over time and therefore remain likely after the knowledge cutoff, e.g., 3.12 before and 3.94 after, therefore attenuating apparent memorization.

Across both sources of content and all measures of memorization, we find evidence of a significant decrease in the accuracy of models after their knowledge cutoff. Specifically, for text in general, the decrease after the cutoff is roughly 1.3\% \textit{absolute}, growing to a decrease of 3.0 to 4.3\% for numeric content only, and up to a 9.6\% decrease for the least significant token of each numeral. These are absolute changes. For example, a decline of 9.6 percentage points from an in-sample accuracy of 59.6\% would leave an out-of-sample accuracy of 50.0\%. After controlling for general trends in the features of content by leveraging a staggered difference-in-differences design, we find that these estimates shrink but are still statistically significant and economically relevant, e.g., the 9.6\% decrease shrinks to 4.6\% in the staggered design.

Motivated in part by the exposure results from the experiment, we note that the memorization of numerical content could come from repeated exposure to the same numbers across content, e.g., January 6, 2021. Thus, we label every number in our sample using GPT-6 Luna as either economically relevant (figures such as revenue, COGS, gross margin, net income, subscribers, etc.) or irrelevant (dates, times, reporting periods, document reference numbers, etc.). We find evidence that economically relevant content is indeed memorized, e.g., the before-after estimate for such content in Reuters articles is $-12.4$\% and highly significant. As a robustness check, we also perform our analyses on a random sample of content from the Refinitiv dataset and find similar inferences.

In our second set of tests, we adopt the approach of \citet{lopezlira2025memorization} which directly prompts models to recall realized closing prices of major stock indexes, monthly index returns, and U.S. macro indicators such as housing starts. Consistent with the evidence presented in \citet{lopezlira2025memorization} for GPT-4o, across all specifications and domains we find evidence of memorization, i.e., changes in accuracy after the cutoff ranging from $-5.0$\% for daily index closes to $-8.9$\% for U.S. macro indicators in the staggered design.

In our third set of tests, we have the model perform forecasting tasks such as predicting the S\&P 500 return from 10 minutes before to 20 minutes after FOMC releases, the return to Reuters articles, future firm financials such as sales, gross margin, COGS, and diluted earnings per share, and the return to earnings announcements. Across all tasks and specifications, we find evidence of memorization in the form of post-cutoff decreases in accuracy of 0.1 to 1.4\%. While these decreases may seem economically small, the lift over random chance documented by prior literature for many of these tasks is of this magnitude \citep[see, e.g.,][]{levy2026caution,chen2022expected}.

Collectively, this evidence is consistent with the notion that memorization of economically relevant content is prevalent, on average, across the sample of more than 160 models we study. This content varies from broad macro trends which almost surely appear in pre-training data repeatedly to more micro-focused data such as firm-specific results. As such, it is possible that in-sample evaluations of AI models on tasks where knowledge of these outcomes is useful will lead to overly optimistic estimates of performance.

In the final portion of our study we ask whether scaling pre-training data mitigates this memorization, and if so, whether it fully eliminates it (see, e.g., Figure~\ref{fig:training-tokens-and-reuters-accuracy-min10}, panel~(b)). We follow prior literature and measure pre-training scaling as the ratio of pre-training data to the number of active non-embedding parameters in the model. We then include the base-2 logarithm of this term as an interaction throughout our earlier designs to assess the extent to which scaling mitigates memorization. We apply the base-2 logarithm so that the coefficient on this term represents the effect of doubling the ratio, i.e., either doubling pre-training data volume or halving model size. 

Across our earlier samples of Refinitiv content, tasks of \citet{lopezlira2025memorization}, and forecasting, we continue to find evidence of memorization. Additionally, we find that scaling mitigates this memorization, i.e., a positive and significant effect across nearly all samples and specifications. However, this effect is generally smaller than the change in predictive performance after the cutoff, suggesting that a single doubling of scale is not sufficient to eliminate memorization.

For example, accuracy on U.S. macro indicators decreases by 8.8 percentage points, and each doubling of the scaling ratio reduces this gap by 0.9\% absolute. This implies that 9.63 doublings of the ratio, i.e., roughly 792 times as much pre-training data, are needed to mitigate the average effect. Other tasks are less severe, e.g., mitigating the memorization of firm financial statements requires just 3.24 doublings, i.e., 9.5 times as much pre-training data.

Collectively, the results across our controlled experiment and observational study show that the manifestation of memorization in AI models is nuanced and dependent on a variety of factors such as the volume of pre-training data, the number of exposures to specific pieces of knowledge, and the lag in training tokens since the last time the content was seen. Since researchers generally cannot observe many---if any---of these factors, it is likely prudent to assume that some bias exists when estimates are drawn in-sample relative to a model's knowledge cutoff. This is not an unfamiliar concern to empirical researchers, who are generally familiar with developing careful research designs to mitigate bias while accepting that some will likely persist.

Our results should be of interest to academics and practitioners alike. In the case of academics, AI models are commonly used in research today as a stand-in for a research assistant, to derive constructs used for downstream inference, or as an observational unit of study. Relatedly, many practitioners are adopting AI either for generic non-predictive tasks or forecasting. 

In any of these use cases, models are likely to exhibit bias based on the content to which they were frequently and recently exposed during training. As such, steps to address it should be taken, such as using highly over-trained models (ratios of pre-training data to model size exceeding 1,000), focusing on samples which are out-of-sample relative to the model's knowledge cutoff (or robustness checks based on the cutoff), and avoiding sampling at temperature zero (although this does not actually change the model's knowledge but merely reduces the likelihood that it manifests in the output).

\section{Background and Related Work}

\subsection{Scaling Laws and the Growth of Inference-Time Compute}

Scaling laws in computer science research generally model how an outcome of interest---such as performance on a held-out set of data---varies when the intensity of a given factor is increased. For example, \citet{hestness2017deeplearningscalingpredictable} show empirically that performance of models on held-out data increases predictably following a power-law relationship with a variety of factors such as model and training data size. Studying language models specifically, \citet{kaplan2020scaling} find that the loss on held-out data decreases monotonically as compute is scaled, i.e., either through training a larger model on the same data or the same model on more data---where ``more data'' is assumed to be additional draws from an i.i.d. token stream. Recognizing that compute budgets are generally fixed, the authors use their data and fitted scaling law to answer the question of how to allocate a fixed compute budget between model and dataset size. 

For a model the scale of GPT-3, the results from \citet{kaplan2020scaling} suggest training for 0.4 to 0.7 tokens per parameter depending on the exact training setup. The GPT-3 technical report indicates that the model was trained on roughly 1.7 tokens per parameter, slightly exceeding the ratios suggested by these scaling laws \citep{brown2020language}. \citet{hoffmann2022compute} revisit this question using much larger models and find that the results of \citet{kaplan2020scaling} are largely driven by studying small models. After scaling to include larger models, \citet{hoffmann2022compute} estimate that training models for 20 tokens per parameter is compute optimal. This is roughly 29 to 50 times as much training data as previously estimated for a GPT-3-scale model and roughly 12 times as much data as was used to train GPT-3.

Recognizing that a model's life-cycle is just beginning once pre-training is complete, \citet{sardana2024beyond} note that additional compute is needed to actually run the model as it is serving users, i.e., at ``inference time.'' Along these lines, larger models require more compute at inference time than comparatively smaller models. As such, after accounting for inference-time compute, it may be beneficial to train a smaller model for longer than compute-optimal estimates would suggest. Indeed, \citet{sardana2024beyond} highlight that depending on the expected volume of inference, training for 1,000 or more tokens per parameter may be optimal.

Training to extreme ratios of tokens per parameter was further motivated by the advent of reasoning models in late 2024 and early 2025, e.g., DeepSeek-R1 \citep{guo2025deepseekr1}. Such models can consume orders of magnitude more inference-time compute than non-reasoning models. As such, the general trend in the frontier-scale models has been to train models on increasing volumes of data, with some models being trained on 10,000 or more tokens per parameter.

\subsection{Memorization in AI Models}

A large literature in computer science establishes that large language models (LLMs) can memorize training data \citep[see, e.g.,][]{carlini2021extracting,carlini2023quantifying,zhang2023counterfactual}. While models can memorize training data, they have a finite capacity, which therefore limits how much memorization can occur. For example, \citet{morris2026memorize} estimate that the standard transformer architecture has a capacity of roughly 3.6 bits per parameter, e.g., a 1B-parameter model could memorize roughly 0.45 gigabytes worth of truly unique training data, and show that as a model is trained on volumes of data exceeding its capacity, it is forced to generalize beyond memorization. Using a sample of relatively small models---less than 1B parameters---\citet{morris2026memorize} estimate that memorization is negligible for models trained on more than 100 tokens per parameter, i.e., effectively all modern models.

Using a controlled experiment, \citet{wei2026hubble} vary the frequency and timing of exposure to specific pieces of content during training. They find that membership inference attacks meant to detect whether an observation was in the model's training data, i.e., indicia of memorization, are effective even when the model is trained on 500 tokens per parameter. The difference from the findings of \citet{morris2026memorize} is likely attributable to the fact that real-world training data---even after deduplication---has substantial correlation across observations. This suggests that even in extreme over-training regimes such as 1,000 tokens per parameter or more, memorization may still persist.

\subsection{Look-Ahead Bias}

Researchers in accounting and finance have long recognized the importance of avoiding the introduction of look-ahead bias when constructing out-of-sample estimates of performance \citep[see, e.g.,][]{banz1986sample,ou1989financial,brown1992survivorship,carpenter1999survivorship,campbell2008predicting,welch2008comprehensive,ljungqvist2009rewriting,hou2012implied,bochkay2014enhancing,chychyla2014standardization,mclean2016academic,bochkay2019mda,gu2020empirical,chen2022predicting,huang2023finbert,bybee2024business,cao2024manmachine,dekok2025chatgpt,cao2026seeinggoal,dehaan2026tabular,dehaan2026unexploited,dou2026supervised}. Across a variety of settings this can prove particularly difficult even when extreme care is taken. For example, data vendors may backfill data such that researchers believe that look-ahead bias is not a problem, when in reality it is \citep{ljungqvist2009rewriting}. In some cases, the existence of look-ahead bias is sufficiently unclear from the perspective of researchers that it is difficult to bound the magnitude of its bias \citep[see, e.g.,][]{vanbinsbergen2023man,zhang2025revisited,vanbinsbergen2026corrigendum,vanbinsbergen2026reply,rfs2026expressionconcern}. Across this literature, however, it is largely agreed that look-ahead bias has the potential to explain the entirety of apparent predictive ability and therefore should be avoided judiciously.

In this context, a somewhat curious phenomenon has emerged with the rise of large language models and AI: researchers frequently use LLMs and AI systems to create constructs which are subsequently used in archival analyses that are in-sample relative to the models' knowledge cutoffs. In response, a literature has emerged which focuses on the existence of look-ahead bias in LLMs and solutions to address it. 

For example, \citet{sarkar2025lookahead} find that when asked to forecast firms' risks for 2020 from autumn 2019 earnings calls, Llama 2 mentioned COVID-19 in 6.8\% of responses. \citet{levy2026caution} studies earnings prediction and finds that estimates of performance are biased upwards by roughly 3-5\% depending on the model.  Studying a comparatively macro-focused setting, \citet{lopezlira2025memorization} show that GPT-4o can recall daily closing prices of major indexes, monthly returns, and U.S. macro indicators verbatim when they have been realized prior to its knowledge cutoff.

\begin{figure}[!htbp]
  \centering
  \singlespacing
  \includegraphics[width=\linewidth]{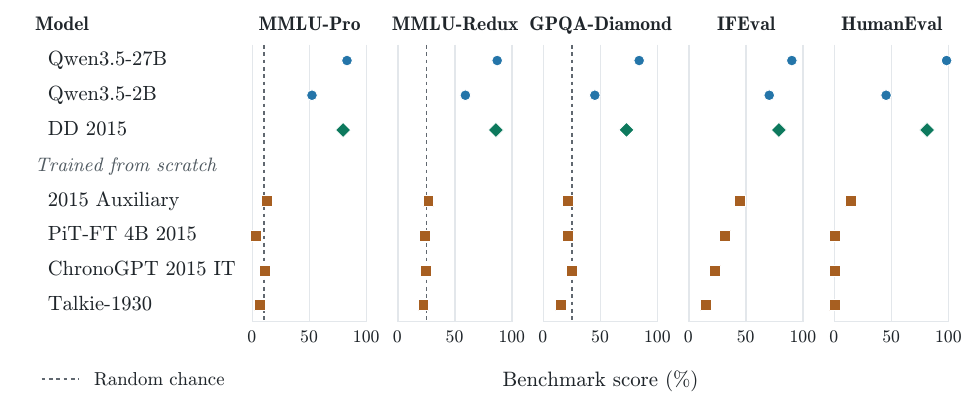}
  \caption{General-purpose benchmark performance of point-in-time and Qwen3.5 models.
    DD 2015 applies Divergence Decoding (DD) to Qwen3.5-27B, using auxiliary models
    to approximate a 2015 point-in-time model \citep{merchant2026divergence}.
    The 2015 Auxiliary row evaluates the DD retain model on its own.
    The DD 2015 evaluation uses layer-48 feature steering with the degeneration guard disabled.
    Scores come from the \href{https://frontiertopit.com/\#benchmarking}{Instruct evaluations
    in the Utility benchmark suite}. PiT-FT, ChronoGPT, and Talkie are from
    \citet{kelly2026scaling}, \citet{he2025instructiontuningchronologicallyconsistent}, and
    \citet{levine2026talkie}, respectively. The three multiple-choice benchmarks report
    accuracy, with dashed lines indicating uniform guessing. IFEval averages strict and loose
    accuracy at the prompt and instruction levels. HumanEval reports pass@1.
    Talkie-1930 uses larger evaluation samples on MMLU-Pro (12,032 vs.\ 420 questions)
  and MMLU-Redux (5,330 vs.\ 1,710).}
  \label{fig:utility-benchmarks}
\end{figure}

Attempts to address look-ahead bias typically fall into one of three categories: (i) training models from scratch, (ii) altering the data distribution, or (iii) removing the knowledge from models, i.e., unlearning. Focusing on the first approach, a variety of researchers have developed models with historical knowledge cutoffs \citep[see, e.g.,][]{costello2023representations,drinkall2024time,rahimikia2024revisitingllms,sarkar2024storieslm,he2026chronologically,kelly2026scaling,sarkar2026economic,yan2026datedgpt}. While these approaches provide a strong guarantee that the models are free from \textit{informational} look-ahead bias, their performance and capabilities are far from those of comparably sized models provided by labs such as Qwen (see, e.g., Figure~\ref{fig:utility-benchmarks}). As such, other attempts to address look-ahead bias aim to mitigate the bias while maintaining comparatively more model utility.

The first alternative is to change the data distribution. These methods typically involve masking the input provided to a model in an attempt to ``anonymize'' it. For example, \citet{glasserman2024assessing} remove company identifiers from headlines before asking a model to score sentiment. \citet{engelberg2025entity} build on this approach by iteratively masking and paraphrasing the content until a model is no longer able to recognize the source of the content. While these solutions may or may not be effective, evaluations that use masking do not estimate expected out-of-sample model performance unless masking is also intended for out-of-sample use. This is because the data distribution has been altered from what the model will see when applied out-of-sample.

The second alternative which aims to address look-ahead bias while retaining frontier-level model utility leverages techniques from the unlearning literature within computer science. This literature studies general methods for removing knowledge from a model \citep[see, e.g.,][]{li2024wmdp,maini2024tofu,yao2024unlearning,zhang2024negative,shi2025muse}. Notably, unlearning time-dependent knowledge is just a special case of these broader methods. Along these lines, finance-focused work in this area generally finds that these unlearning methods and inference-time approaches are effective for addressing look-ahead bias \citep{merchant2025fast,merchant2026divergence,li2026summoningoracleslayit} while causing minimal degradation of the model (see, e.g., Figure~\ref{fig:utility-benchmarks}). While these techniques have been shown to be effective, it is well known that ``unlearned'' knowledge can re-emerge \citep[see, e.g.,][]{zhang2025catastrophic}, particularly when optimization pressure is applied \citep{hu2025unlearning,wang2025invariance}, e.g., to find the prompt that maximizes expected trading profits. As such, it is unclear how robust these methods are when applied in realistic scenarios.

Collectively, the trends in training AI models on increasing volumes of data per unit of capacity, e.g., tokens per parameter exceeding 1,000, and focus on learning general capabilities rather than time-dependent knowledge raise the question of how much look-ahead bias persists in modern AI models. This is particularly relevant given that the look-ahead bias literature effectively stops examining models released after GPT-4o. The training regime has changed substantially since GPT-4o's release. We extend the existing literature by examining this question through a controlled experiment and a large-scale observational study.

\section{Assessing Look-Ahead Bias Through a Controlled Experiment}
\label{sec:controlled_experiment}

In this section and the next, we seek to measure how look-ahead bias manifests in AI models across a broad set of models and training regimes. We examine this through two main lines of inquiry. First, in this section, we study a controlled experiment involving models with 1 billion or 8 billion parameters trained on nominal budgets of 100 billion or 500 billion tokens. This provides the highest-quality evidence on memorization and scaling, but is limited to scales below those of frontier models. To provide evidence at frontier scale, we conduct an observational study of changes in performance around the knowledge cutoffs of more than 160 models. Across both lines of inquiry we consider the effects of scaling on look-ahead bias with the goal of understanding at what level of scaling look-ahead bias might disappear.

\subsection{Design and Measurement}

Our controlled experiment follows the design of \citet{wei2026hubble}. Specifically, control models are trained on a set of pre-training data as is standard today. Treated models are trained on the same corpus of pre-training data except that at random times during the training process treatment articles are inserted such that they replace portions of the control data. This ensures that the models at any given time during the pre-training process have been trained on the same volume of tokens.

The base corpus is the widely used and high-quality DataComp for Language Models (DCLM) corpus assembled from Common Crawl dumps \citep{li2024datacomplm}. The treatment corpus is a random sample of 3,823 pieces of content. DCLM is then deduplicated against the treatment corpus to minimize any overlap between the control and treatment corpuses, i.e., content in DCLM which is similar to the treatment corpus is removed. Each piece of treatment content is then randomly assigned an exposure level varying from zero to 256 exposures. Finally, the exact timing of each exposure is randomly assigned.

Control and treatment models of 1 billion and 8 billion parameters each are then trained to 100 billion and 500 billion tokens, i.e., eight complete pre-training runs in total. Throughout the pre-training runs, model checkpoints are saved every 4 billion tokens. This design enables us to examine how memorization varies as a function of model size, training data size, exposure count, and lag since last exposure.

Prior literature measures memorization through a variety of methods such as the rate at which a model outputs sequences that match its training data verbatim, the ability to correctly separate pieces of content known to be in the model's training data from those that are not, or the likelihood of a set of tokens under the model's output distribution. 

While there are a variety of different ways to assess memorization, we employ expected next-token accuracy as our main measure because it is comparatively intuitive to understand relative to other measures from the memorization literature in computer science \citep[see, e.g.,][]{zhang2025minkimprovedbaselinedetecting}.\footnote{Many of the measures from the computer science literature such as Min-K\% or Min-K\%++ are related to next-token likelihood or highly correlated with it. In untabulated results, we find that using these other measures generally strengthens our inferences. However, since these measures are less intuitive to understand, e.g., Min-K\% which averages the log probabilities of the K\% of observed tokens assigned the lowest probabilities, we choose to present our results based on expected next-token accuracy.} Specifically, at each checkpoint, we pass the actual text through the checkpoint and collect the probability assigned to the correct next token in the text. For a fixed model size and training budget, let $x_i=(x_{1},\ldots,x_{n_i})$ denote the input sequence for passage $i$, and let $p_t^m$ denote the probability distribution of model $m$ at checkpoint $t$, where $m\in\{T,C\}$ indexes the treatment and control models. Accuracy is then
\begin{equation}
A_{it}^{m}=100 \times \frac{1}{n_i-1}\sum_{j=2}^{n_i}p_t^m(x_{j}\mid x_{<j}).
\label{eq:experiment-expected-accuracy}
\end{equation}
This is the expected percentage of correct next-token predictions when sampling from the model at unity temperature.

We then measure memorization as the treatment-minus-control difference in accuracy, adjusted by the corresponding difference for passages assigned zero insertions. Let $\mathcal{S}_0$ contain the passages in the treatment corpus which were randomly assigned zero insertions. The adjusted treatment-minus-control difference is then
\begin{equation}
G_{it}=\left(A_{it}^{T}-A_{it}^{C}\right)-\frac{1}{|\mathcal{S}_0|}\sum_{h\in\mathcal{S}_0}\left(A_{ht}^{T}-A_{ht}^{C}\right),
\label{eq:experiment-adjusted-accuracy-gain}
\end{equation}
where both differences compare paired models of the same size and training budget at the same checkpoint, and the second term accounts for the accuracy gap between the two runs on content which was randomly assigned to zero exposures. We refer to $G_{it}$ as the ``probability gain.''

\subsection{Results}

Table~\ref{tab:experimental-contrasts} presents results for changes in the probability gain along various dimensions of experimental variation. Consistent with prior literature \citep[see, e.g.,][]{carlini2023quantifying,morris2026memorize,wei2026hubble}, in Panel A we find that increasing model size leads to an increase in memorization. Specifically, increasing from 1 billion parameters to 8 billion, i.e., 3 doublings of model size, leads to an increase of roughly 3.9 percentage points in the gain---corresponding to an 11\% increase relative to the baseline. We also find that increasing training data volume decreases memorization \citep[see, e.g.,][]{morris2026memorize,wei2026hubble}. Specifically, increasing training data volume from 100 billion to 500 billion tokens, i.e., roughly 2.32 doublings of the training data volume, leads to a decrease of roughly 4.9 percentage points in the probability gain.

\begin{figure}[!htbp]
  \centering
  \singlespacing
  \makebox[\linewidth][l]{\textbf{(a)}\quad Decay by exposure count}\par\smallskip
  \includegraphics[width=\linewidth]{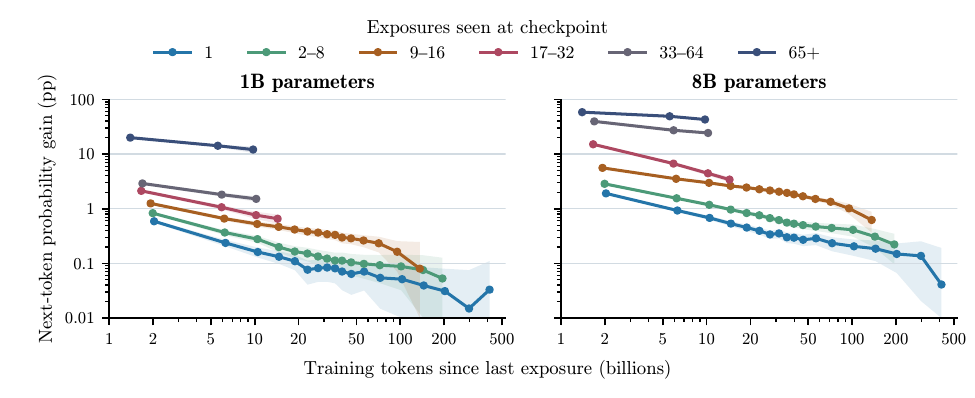}\par\medskip
  \makebox[\linewidth][l]{\textbf{(b)}\quad Single-exposure decay by insertion window (8B)}\par\smallskip
  \includegraphics[width=.8\linewidth]{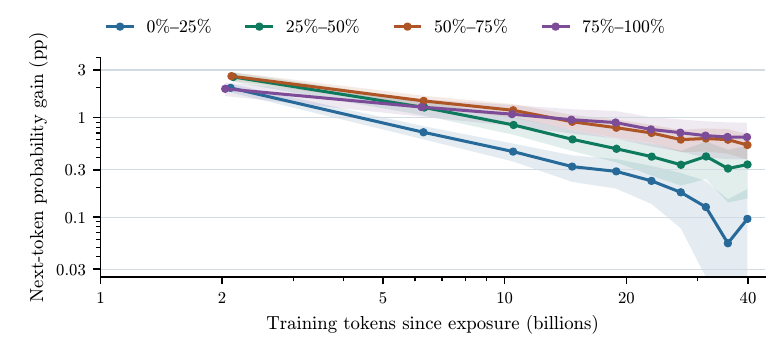}
  \caption{This figure plots the gain in correct next-token probability over the course of a 500 billion token pre-training run. For each piece of content, we average the probability assigned to the observed next token over all scored positions, conditioning on the actual preceding tokens at each position. Gain is defined in Eq.~\ref{eq:experiment-adjusted-accuracy-gain}.  Panel (a) groups content by exposures seen at the respective checkpoint. Panel (b) follows a fixed set of single-exposure content within each window of the pre-training process. Windows are defined by the share of training completed at the content's single exposure. 95\% confidence intervals clustered by source document are presented as shaded bands.}
  \label{fig:memorization-probability-decay}
\end{figure}

Figure~\ref{fig:memorization-probability-decay} panel~(a), presents the probability gain as a function of training tokens since the last exposure to a piece of content, i.e., ``lag.'' For content to which the model is exposed \textit{only once}, the increase in memorization at a lag of 2 billion tokens is 0.59\% and 1.90\% absolute for the 1-billion- and 8-billion-parameter, respectively. At a lag of roughly 400 billion tokens, these estimates are 0.03\% and 0.04\%, respectively, and both 95\% confidence intervals include zero.

Prima facie, these results suggest that one can ``scale past memorization'' vis-à-vis increasing training data volume---at least locally on average within the scale of our experiment. However, looking across exposure frequency we see a more nuanced picture. Specifically, when a model sees a piece of content 16 or fewer times over the course of 500 billion training tokens, memorization in the final model is relatively mild, with average probability gains of 0.18 and 1.2 percentage points for 1 and 2-16 exposures, respectively. Above 16 exposures memorization is substantially higher in the final model. Specifically, for 17-64 and 65+ exposures the gains are 25 and 52 percentage points, respectively. These results are consistent with prior literature which finds a sharp increase in memorization for sequences of content which appear repeatedly in pre-training corpora \citep{kandpal2022deduplicating,carlini2023quantifying}.

In Figure~\ref{fig:memorization-probability-decay}, we see that memorization of these more frequently exposed pieces of content is also slower to decay. Collectively, these results suggest that scaling past memorization would require at a minimum (i) careful deduplication of content to minimize repeated exposure and (ii) minimal correlation across pieces of content. In the case of broad macroeconomic trends, satisfying these criteria is likely to be challenging.

\subsection{Scaling Law for Memorization}
\label{sec:memorization-scaling-law}

Next, we follow the extant literature by fitting a multiplicative scaling law to the experimental data. Specifically, we model the adjusted gain in expected next-token accuracy as a function of model size, training data volume, exposure count, and lag since last exposure in training tokens. Let $N$ denote model size, $D$ the number of tokens in the training data, $E$ the exposure count, and $L$ training tokens since the most recent exposure. $N$, $D$, and $L$ are measured in billions. The predicted gain is then
\begin{equation}
\widehat G=A N^\alpha D^\delta E^\beta (1+L)^\gamma.
\label{eq:memorization-scaling-law}
\end{equation}
We refer to this as the ``full power law'' specification since each of our four factors of interest enters the functional form. To highlight changes in observed scaling effects, we additionally estimate reduced parameter forms following those which are standard in the literature \citep[see, e.g.,][]{kaplan2020scaling,hoffmann2022compute,morris2026memorize}. 

Estimation is based on the sample of 15,292 observations: the gain associated with 3,823 pieces of content---for which exposure count and timing were randomized---measured using the final 1B- and 8B-parameter models trained for 100B and 500B tokens, i.e., 3,823 pieces of content times two model scales times two training data volumes. All specifications use this sample and are estimated via nonlinear least squares. Standard errors are clustered by source document. The table reports the implied percentage change in predicted probability gain when each factor is doubled, holding the others fixed.

Table~\ref{tab:scaling-endpoint-probability_gain} presents results for four specifications. In Column~(1), we estimate the ``standard'' scaling law which models the outcome as a function of model and training data size \citep[see, e.g.,][]{hoffmann2022compute}. Consistent with prior literature and our experimental contrasts, we find that memorization is increasing in model size and decreasing in training data volume. Further, the coefficients on these factors are of comparable sizes, consistent with the notion that scaling both factors equally will hold memorization constant while yielding better performance \citep{hoffmann2022compute}.

Next, we introduce exposure fixed effects, $A_E$, which allow for a separate scale at each level of exposure. We find that the signs of the effects of scaling model size and training data volume are unchanged and the coefficients remain similar in relative scale but that both shrink in size. These results are consistent with a given exposure frequency causing a level shift in memorization irrespective of model size or training data volume.

Maintaining the exposure fixed effects, we next introduce a term for the lag since a piece of content was last seen. We find that the effect of model size is largely unchanged, the effect of training data volume shrinks, and the magnitude of the lag exponent is roughly 71\% of the magnitude of the training-volume exponent. In this specification, multiplying $1+L$ by roughly 2.64 has the same effect as doubling training data volume.

Finally, in Column~(4) we estimate the full power law form which replaces exposure-level fixed effects with an explicit multiplicative term for exposure frequency. Again we find that the effect of scaling model size is largely unchanged and that the effect of increasing training data volume shrinks relative to each of the specifications in Columns (1) through (3). Further, we find that the effect of lag is greater than that of training data volume alone and that doubling exposure count is the largest single effect influencing memorization. In this specification, the effect of exposure is roughly 2.93 times that of training data volume, implying that offsetting the effect of doubling exposure count would require a nearly eight-fold increase in training data volume---notably, without further increasing exposure, i.e., in practice one needs to scale the data eight-fold without accidentally increasing exposure.

In Appendix Table~\ref{tab:scaling-endpoint-membership} we estimate these scaling laws using more traditional---but less intuitive---measures of membership inference and find similar results. We interpret this as evidence that the patterns in Table~\ref{tab:scaling-endpoint-probability_gain} are therefore not an aberration of our measurement choices. Collectively, our results suggest that scaling past memorization through increasing training data volume alone may be effective for infrequently exposed content but is likely infeasible for more common content and trends---such as macroeconomic news or widely disseminated financial results.

\section{Large-Scale Observational Evidence on Look-Ahead Bias in AI Models}
\label{sec:observational-study}

In this section, we augment our experimental results with an observational study of larger models and training data scales. A core identification challenge with any study of AI models---even ``open-weight'' ones like those we study---is that very few model providers are truly open about the entirety of their training process. For example, OpenAI released \texttt{gpt-oss-120b} as open-weight but did not disclose what the model was trained on nor for how many tokens. As such, we cannot be sure whether any given piece of content actually appears in the model's training data, let alone how often or when it appeared, both of which are important factors based on the experimental results.

We address this challenge through three main design decisions. First, we choose to study content which is both (i) inherently unstable over time and (ii) very likely to be in models' training data. Second, since the content is changing along the time dimension, we use changes in performance around models' knowledge cutoffs as indicia of memorization. Third, we leverage other models with later knowledge cutoffs to control for general changes in the characteristics of content over time.

\subsection{Sample Construction}
\label{sec:observational-sample-construction}

``News,'' by definition, is arguably constantly changing over time. Thus, it provides variation which can be exploited to measure memorization in AI models by comparing the likelihood of content released before and after a model's knowledge cutoff. Along these lines, we construct our sample from the Refinitiv News Dataset which contains firm-issued press releases and Reuters articles. The sample begins in January 2020 and runs through June 2026. We choose this time period for two main reasons. First, because it contains roughly two years worth of pre-period data prior to the earliest knowledge cutoff in our set of models, Second, the Refinitiv News data to which we have access ends June 2026. 

Only the first recorded version of each press release or story is retained, with eligibility restricted to stories containing a single U.S. equity identifier and an unambiguous firm match. Duplicate headlines within each source and month are removed. Articles with bodies shorter than 400 tokens are excluded.

Within this set of Refinitiv News data, we seek to assemble a sample which is very likely to have been in models' pre-training data. It is well known that dumps of data from the Common Crawl are used to assemble pre-training corpora \citep[see, e.g.,][]{brown2020language,raffel2020exploring,askell2021general,groeneveld2024olmo,li2024datacomplm,penedo2024fineweb,yang2025qwen1m}. Given the evidence that Common Crawl dumps are used for pre-training, we take the full set of content from the Refinitiv dataset and attempt to match each piece to content contained in a \textit{single} Common Crawl dump from after our sample ends.

Our matching process uses three types of passages from each eligible piece of content: (i) the headline and first 256 words, (ii) the headline and text surrounding a selected numerical amount, when available, and (iii) successive, nonoverlapping segments of up to 1,024 tokens covering the body. Similarity is measured by the cosine similarity between the embeddings of these passages and the retrieved web text. Inclusion requires at least one passage pair with a similarity of 0.99 or higher. 

We note that this approach is intentionally strict and that our goal is not breadth of matches but instead high precision. Along those lines, these requirements yield 4,842 pieces of content linked to the Common Crawl dump. These span 3,928 press releases and 914 Reuters articles. Henceforth, we refer to this as the ``high-similarity'' sample of PRs and articles.

Since this process clearly introduces selection bias, we also assemble a random sample of content. To ensure that this sample is relatively balanced across firms and time, we stratify by month and decile of firms' news coverage based on RavenPack during our pre-period of 2020 through 2022. The Coverage variable ranks firms by their 2020--2022 story counts within each source's full random sample and groups those ranks into deciles. Decile $d$ is coded as $(d-1)/9$, so Coverage is 0 in the lowest decile and 1 in the highest. Whenever results are tabulated for the high-similarity sample, we also tabulate results for the random sample in Appendix~\ref{app:random_article_sample}.

Finally, we assemble a sample of 164 open-weight model checkpoints from providers including Google, OpenAI, DeepSeek, Qwen, Moonshot, and Z.ai. These span model sizes ranging from 268 million parameters to more than 2 trillion and training data volumes ranging from 0.6 tokens per parameter to 60,000. For each of these checkpoints, we run inference using the highest-precision ``default'' variant of the released model, e.g., BF16 in the case of \texttt{meta-llama/Llama-3.1-405B} and MXFP4 for \texttt{openai/gpt-oss-120b}. When a given model has multiple versions of its weights available, we use the earliest version.

\subsection{Measurement and Design}
\label{sec:observational-design-measurement}

Our main variable of interest is again the expected next-token accuracy (Equation~\eqref{eq:experiment-expected-accuracy}). We measure this accuracy over three distinct types of content. First, we measure next-token accuracy over all text akin to our measurements in Section~\ref{sec:controlled_experiment}. While this is comparable to our experimental setup, there are good reasons to expect measurements over all text to be biased. For example, many firms use the same language quarter over quarter:

\begin{quote}
\texttt{\{COMPANY NAME\}} today announced financial results for its fiscal \texttt{\{YEAR QUARTER\}} quarter ended \texttt{\{DATE\}}. The Company posted quarterly revenue of \$\texttt{\{SALES\}} billion, up \texttt{\{GROWTH RATE\}} percent year over year.
\end{quote}

Further, some news sources create their content using templates \citep[see, e.g.,][]{blankespoor2018robo}. When this is the case, text-based content may be equally likely before and after a model's knowledge cutoff simply because the content is highly correlated. Alternatively, if the very language models we are studying are used to generate content once they are released, i.e., after their knowledge cutoffs, then we may find that next-token accuracy \textit{increases} after a model's release.

For these reasons, we additionally measure next-token accuracy over all numeric content and, separately, over the least significant token (1LST) of each numeral. The 1LST is the final eligible numeric token, which may contain more than one digit. The 1LST variant is motivated by the fact that general levels of financial statement figures such as revenue tend to be sticky over time while the trailing digits exhibit more entropy. For example, Apple's revenue from 2021 through 2024 was \$3XX.X billion thus the first digit of their revenue was fairly predictable while the trailing digits were less so. This inherent predictability of leading digits may therefore understate the level of memorization in studies based on the whole number.

For each model checkpoint in our sample, we assign a knowledge cutoff based on either (i) the provider's stated cutoff or (ii) when no cutoff is disclosed, the date the weights were first committed to the repository where they are stored. We then assign each model to a ``cohort'' $c$ based on its cutoff month such that all models in a given cohort share the same cutoff month. We define our pre-period as January 2020 through December 2022. Each cohort's post-period begins after its cutoff month and extends up to 24 months after the cutoff to target balanced pre- and post-periods. The cutoff month itself is always excluded.

We estimate the change in expected next-token accuracy around models' knowledge cutoffs using two specifications. First, we use the before-after estimator \citep[]{heckman_robb_1985_beforeafter} which compares accuracy on content published before and after a model's cutoff. Let $A_{fmtc}$ denote mean accuracy for firm $f$, model checkpoint $m$, and publication month $t$ in cohort $c$. Using checkpoints whose cutoff defines the cohort, the regression is
\begin{equation}
A_{fmtc}=\alpha+\beta_{\mathrm{BA}}\operatorname{Post}_{tc}+\varepsilon_{fmtc},
\label{eq:observational-before-after}
\end{equation}
where $\operatorname{Post}_{tc}$ equals one in the cohort's post-period and zero in its pre-period. The coefficient $\beta_{\mathrm{BA}}$ measures the post-minus-pre change in expected accuracy, in percentage points. While this design is simple and intuitive---and is the primary specification in \citet{lopezlira2025memorization}---a key drawback of its use is that $\beta_{\mathrm{BA}}$ will reflect not only changes in accuracy due to memorization but also general time trends in the predictability of content over time.

To better isolate the effect of memorization on observed changes in next-token accuracy, we employ a staggered differences-in-differences estimator for our second specification. This approach accounts for changes in the predictability of content over time by comparing each cutoff cohort $c$ with models that have later knowledge cutoffs. 

We fix these comparison groups throughout each cohort's time series and ensure that each group contains checkpoints from at least three distinct model families, e.g., Qwen, Gemma, and gpt-oss, whose cutoffs themselves are at least six months following the end of the cohort's post-period. This ensures that the entirety of the cohort's time series falls prior to the earliest cutoff in the comparison group. For example, a January 2023 cohort would have a post-period spanning February 2023 through January 2025 and its comparison group would be comprised of models with cutoffs no earlier than July 2025. A checkpoint can serve as a comparison model in earlier cohorts and as a switching model in its own cohort.

Following \citet{baker2022staggered}, we stack the cohort-specific samples and estimate the following regression
\begin{equation}
A_{fmtc}=\alpha_{cft}+\mu_{cfm}+\beta_{\mathrm{DiD}}\bigl(\operatorname{Switching}_{mc}\times\operatorname{Post}_{tc}\bigr)+\varepsilon_{fmtc}.
\label{eq:observational-staggered-did}
\end{equation}
where $\alpha_{cft}$ are cohort $\times$ firm-month fixed effects, $\mu_{cfm}$ are cohort $\times$ checkpoint-firm fixed effects, and $\operatorname{Switching}_{mc}$ equals one for checkpoints whose cutoff defines the cohort $c$ and zero for comparison checkpoints. The main coefficient of interest is $\beta_{\mathrm{DiD}}$, which measures the change in expected next-token accuracy for switching checkpoints relative to the comparison group.

\subsection{Evidence of Memorization}

\subsubsection{Firm Press Releases and Reuters Articles}

Table~\ref{tab:article-familiarity-high-similarity-probability} presents results from estimating equations~\ref{eq:observational-before-after} and \ref{eq:observational-staggered-did} on the sample of firm press releases and Reuters news articles which were found to be highly similar to content in the Common Crawl dump. When next-token accuracy is measured over all text, we find a modest---0.54\% to 1.27\% absolute---but significant decrease in accuracy across both sources of content and specifications (Columns 1 and 2). Focusing on numeric content only, the decrease in next-token accuracy ranges from 0.798\% to 4.33\% absolute and is highly significant across both sources and specifications. When next-token accuracy is measured only over the least significant token of each numeral, the decrease ranges from 2.90\% to 9.63\%.

\begin{figure}[p]
  \centering
  \singlespacing
  \includegraphics[width=\linewidth]{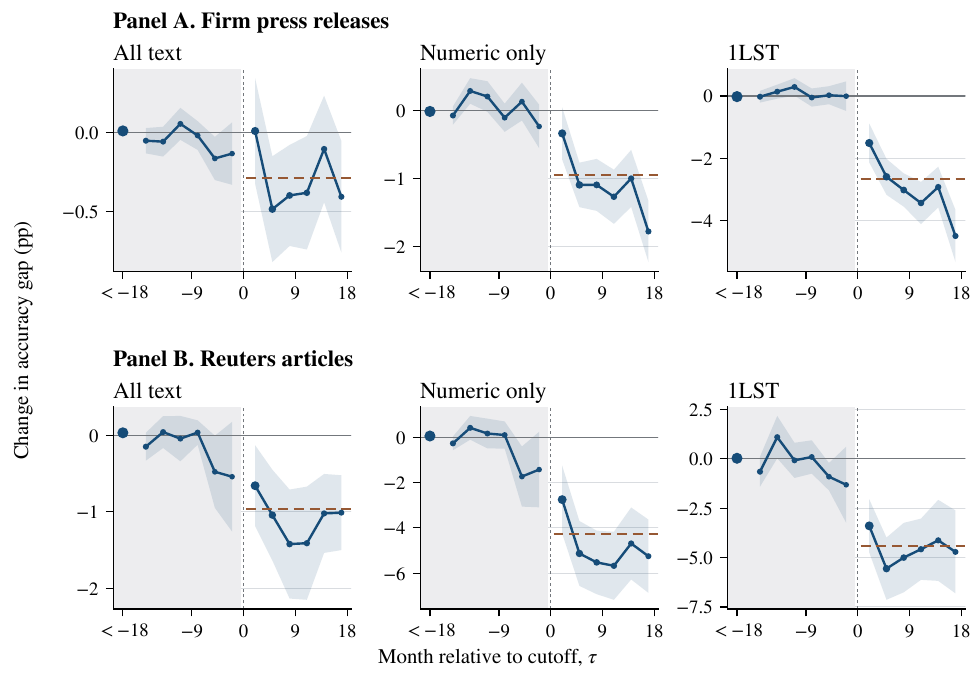}
  \caption{Change in the switcher--control gap in expected next-token accuracy in the high-similarity article sample. 1LST scores the final eligible numeric token of each numeral. The estimates use 3,928 firm press releases, 914 Reuters articles, and 163 checkpoints. Bands and bars show pointwise 90\% confidence intervals.}
  \label{fig:cutoff-article-accuracy}
\end{figure}

Figure~\ref{fig:cutoff-article-accuracy} plots the staggered DiD estimates in event-time around model knowledge cutoffs. In general, we find evidence of a sharp decrease in next-token accuracy around the cutoff with the most pronounced change for the 1LST specification. There is also some evidence of pre-period declines before the cutoff although few of the point estimates are significant at even the 10\% level. Notably, we do not know when model providers actually stop collecting new pre-training data nor whether they do so homogenously across sources. As such, this pre-period trend could be due to providers getting bulk updates at some regular frequency, e.g., quarterly, as academics are accustomed to with providers such as WRDS.

A key takeaway from our experimental analyses is that doubling exposure frequency has the largest effect on memorization across the factors in our scaling law. The results in Table~\ref{tab:article-familiarity-high-similarity-probability} above beg the question as to whether the content being memorized is economically relevant or merely just frequently occurring numbers such as dates, phone numbers, or addresses. To address this possibility, we use GPT-6 Luna to label every number in our sample as either economically relevant or irrelevant. Relevant numbers include financial statement items such as revenue, gross margin, COGS, and net income as well as more firm-specific numbers such as subscriber growth, deliveries, etc.

Table~\ref{tab:article-familiarity-high-similarity-1lsd-relevance} presents results based on splitting the sample used in Columns (5) and (6) of Table~\ref{tab:article-familiarity-high-similarity-probability} based on whether a given number is labeled as relevant or irrelevant. In order to present these results on a common sample, we require that a given piece of content must have at least one relevant number and one irrelevant number. Across all types of numbers, sources of content, and specifications we find evidence of memorization.

For example, the estimates for relevant numbers range from decreases of 1.57\% to 12.4\% and are significant at the 5\% level or stronger. Consistent with the notion that exposure frequency is likely higher for irrelevant numbers such as dates or fiscal periods, we generally find a stronger effect for irrelevant numbers, i.e., the decreases range from 3.19\% up to 10.9\%.

\begin{figure}[p]
  \centering
  \singlespacing
  \includegraphics[width=\linewidth]{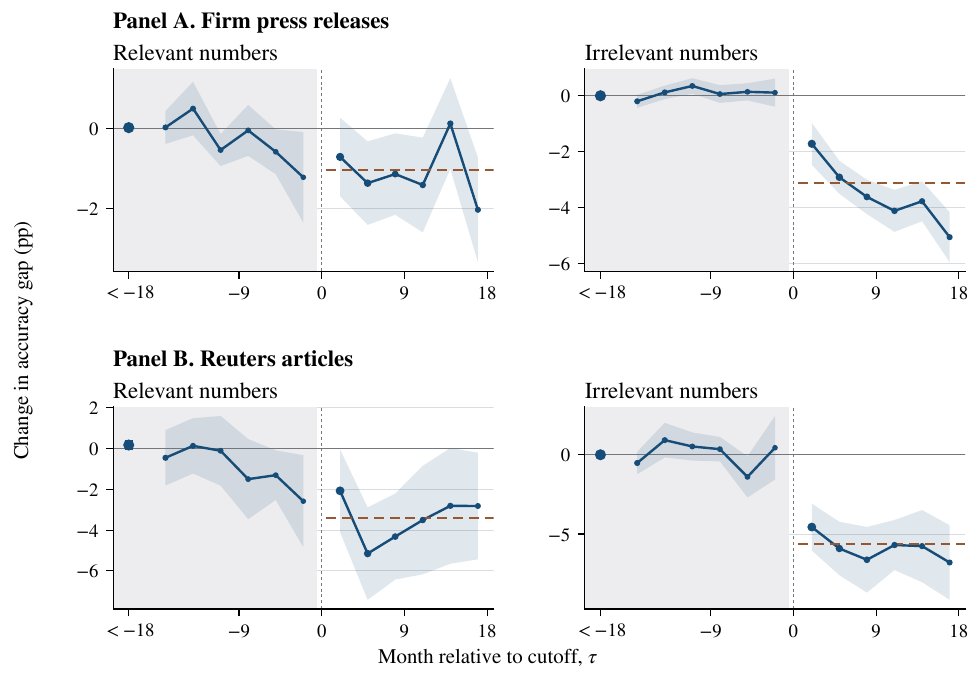}
  \caption{Change in the switcher--control accuracy gap for the least significant token (1LST) of economically relevant and irrelevant numbers. The high-similarity sample contains 3,549 firm press releases and 837 Reuters articles. The estimates use 163 checkpoints. Bands and bars show pointwise 90\% confidence intervals.}
  \label{fig:cutoff-economic-relevance}
\end{figure}

Figure~\ref{fig:cutoff-economic-relevance} plots the staggered DiD estimates in event-time around model knowledge cutoffs. Again we find evidence of a sharp decrease in next-token accuracy around the cutoff with some evidence of a pre-period trend. The most pronounced decrease occurs for irrelevant numbers, e.g., dates, consistent with these being repeated broadly across the pre-training data.

Given potential selection concerns associated with the high-similarity sample, in Appendix Tables~\ref{tab:article-familiarity-full-probability} and~\ref{tab:article-familiarity-random-1lsd-relevance} we present results for the same tests but instead on the random sample of content. In spite of the fact that we have effectively zero insight as to whether this content was in the pre-training data for the 160+ model checkpoints studied, we continue to find strong evidence of memorization. 

Specifically, the before-after estimate of the change in next-token accuracy is highly significant across both sources, all three scoring outcomes, and both number categories. These estimates of the decreases range from 1.51\% up to 4.50\%. The staggered DiD estimates are all negative although only 7 of 10 estimates are significant at the 1\% level. Since this sample was constructed via stratified sampling over firms' pre-period RavenPack news coverage, we estimate an additional version of equation \ref{eq:observational-staggered-did} which additionally measures the change in memorization as a function of coverage. With the coverage interaction, six of the ten DiD estimates at the lowest coverage decile are significant at the 1\% level and seven are significant at the 5\% level. Of the seven, five are negative and two are positive.

Collectively, this evidence is consistent with the notion that the model checkpoints in our sample exhibit statistically significant and economically meaningful memorization of firm press releases and Reuters news articles. Further, while models are likely to have memorized frequently occurring numbers such as dates, this memorization appears to extend to economically relevant numbers such as financial statement items as well. As such, researchers should expect models to exhibit look-ahead bias when evaluated in-sample relative to their knowledge cutoff. In many cases, the bias we document is of the same or similar magnitude as apparent predictive performance \citep[see, e.g.,][]{levy2026caution}.

\subsubsection{Macroeconomic Environment}

Prior work on memorization within the context of economics and finance has focused on the ability of models to recall comparatively broader pieces of knowledge: daily closing prices of major stock indexes such as the S\&P 500, monthly returns of those indexes, and U.S. macro indicator series such as interest rates, inflation, or housing starts \citep{lopezlira2025memorization}. This work generally finds that exact recall is prevalent prior to a model's knowledge cutoff and then decreases dramatically afterwards. However, \citet{lopezlira2025memorization} study just two models---GPT-4o and Llama 3.1 70B---both of which were released prior to the advent of reasoning models and extreme pre-training scaling, i.e., Llama 3.1 70B was trained for roughly 200 tokens per parameter and we estimate GPT-4o's ratio to be around 500.\footnote{The estimate for GPT-4o is inherently speculative since OpenAI has not released details of 4o's architecture nor pre-training (see Figure~\ref{fig:training-tokens-and-reuters-accuracy-min10}).}

In our next set of analyses, we use the design of \citet{lopezlira2025memorization} to study a common subset of the checkpoints used in our earlier analyses---only a subset of checkpoints is used due to data requirements. This subset is comprised of 139 model checkpoints spanning model sizes from 268 million to more than 700 billion parameters and training data volumes of 0.6 to 60,000 tokens per parameter. In total there are 13 tasks considered which span three main categories: (i) daily index closes, (ii) monthly index returns, and (iii) U.S. macro indicators. To ensure comparability with \citet{lopezlira2025memorization}, we follow their approach of measuring the pre-period accuracy over a long time period dating back to as early as 1990.

Table~\ref{tab:ltz-recall} presents results from estimating the change in next-token accuracy on these tasks using the before-after and staggered DiD designs employed in our earlier tests. Across all sets of tasks and specifications we find evidence of a statistically and economically significant decline in accuracy following models' knowledge cutoffs. For example, in the case of U.S. macro indicators, our staggered DiD estimate is a decline of 8.93\% absolute and is significant at the 5\% level. Staggered DiD estimates for index closes and returns are declines of 4.95\% and 5.59\%, respectively. 

\begin{figure}[p]
  \centering
  \singlespacing
  \includegraphics[width=\linewidth]{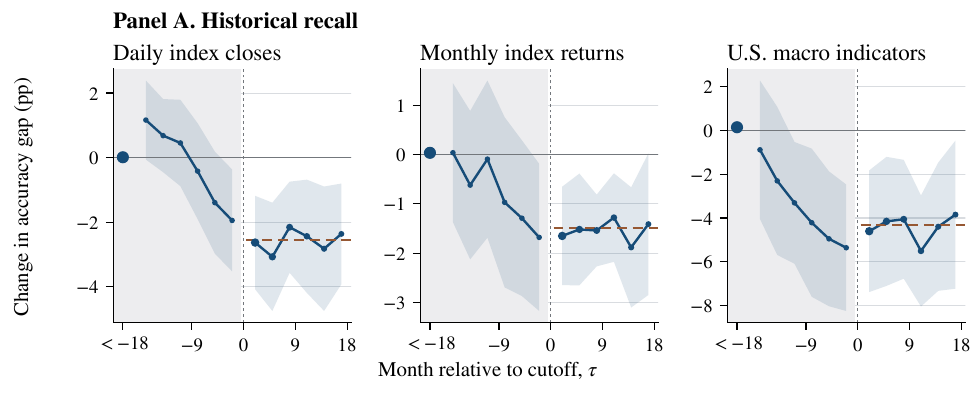}
  \caption{Change in the switcher--control accuracy gap for the least significant token (1LST) of each historical recall answer. The 148 checkpoints contribute 480,528 observations in each index subplot and 977,419 in the macroeconomic subplot. Bands and bars show pointwise 90\% confidence intervals.}
  \label{fig:cutoff-numerical-recall}
\end{figure}

Figure~\ref{fig:cutoff-numerical-recall} plots the staggered DiD estimates in event-time around model knowledge cutoffs. In contrast to the earlier tests, here we find evidence of a pronounced decrease in accuracy well before the knowledge cutoff. For example, in the case of U.S. macro indicators this decrease is statistically significant at the 10\% level or higher beginning at least 12 months prior to the cutoff. Collectively, this evidence is consistent with the notion that the findings in \citet{lopezlira2025memorization} are not specific to GPT-4o but rather extend to a broad sample of models. However, there are significant pre-period trends towards a decline in performance with most of the pre-period estimate coming from the long time series which precedes a narrow window around the knowledge cutoff.

\subsubsection{Forecasting}

Our tests thus far have examined changes around models' knowledge cutoffs in (i) the likelihood of known content (firm press releases and Reuters articles) and (ii) the ability to recall specific numerical figures related to the macroeconomic environment. In our final set of tests, we examine changes in the forecasting ability of models around their cutoffs.

Specifically, we study models' next-token accuracy when predicting the market reaction to FOMC announcements, the market reaction to Reuters articles, future fundamental firm performance, and the market reaction to firms' financial results. Table~\ref{tab:forecast-accuracy} presents results for estimating the before-after and staggered DiD specifications. Across all tasks and specifications, we continue to find evidence of memorization, i.e., the decrease in next-token accuracy ranges from 0.100\% up to 1.38\% with each estimate significant at the 1\% level. The largest decreases in accuracy are for the FOMC returns and firm fundamental financial results which are 1.13\% and 1.38\%, respectively.

\begin{figure}[p]
  \centering
  \singlespacing
  \includegraphics[width=\linewidth]{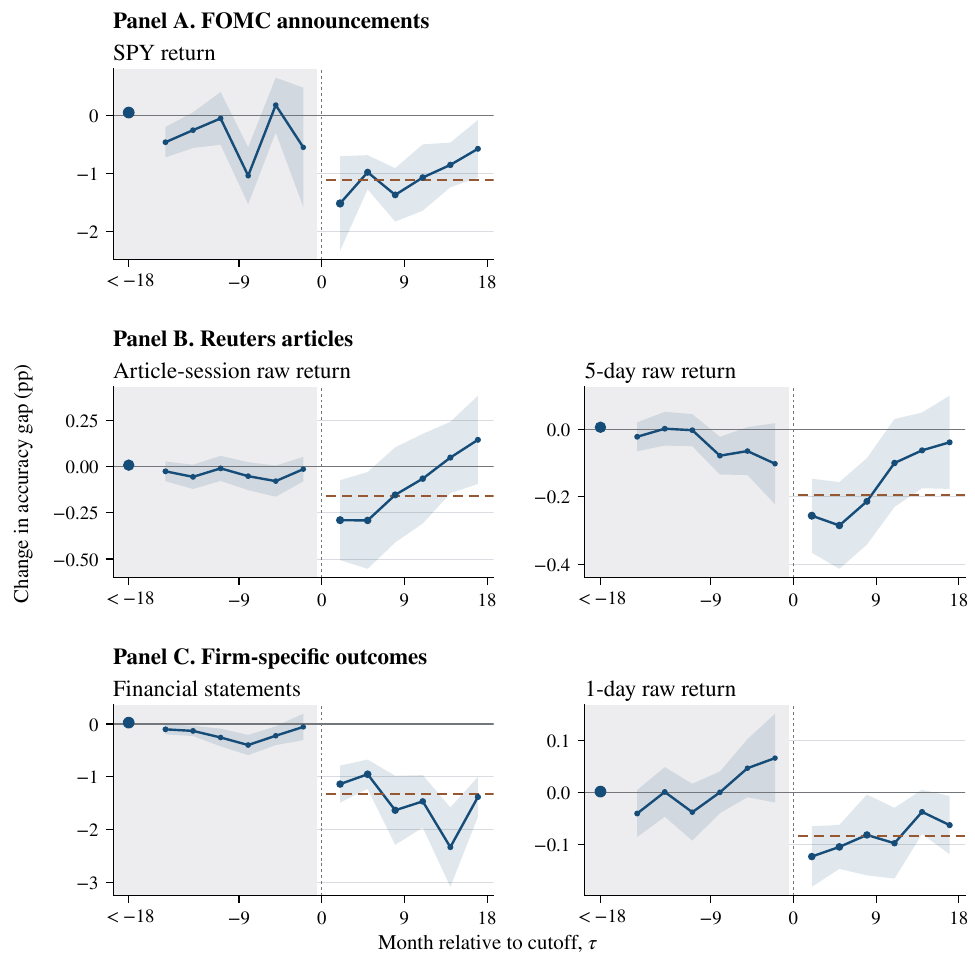}
  \caption{Change in the switcher--control gap in expected next-token accuracy for realized returns and reported financial results. Each subplot uses 163 checkpoints. Panel A covers 49 FOMC releases, Panel B covers 23,853 and 23,837 Reuters articles, and Panel C covers 11,044 and 10,727 firm-years, in subplot order. Bands and bars show pointwise 90\% confidence intervals.}
  \label{fig:cutoff-forecast-accuracy}
\end{figure}

Figure~\ref{fig:cutoff-forecast-accuracy} plots the staggered DiD estimates in event-time around model knowledge cutoffs. Across the five tasks, we generally find evidence of a pronounced decrease in accuracy which is significant at the 10\% level or higher, with little evidence of pre-period trends.

These results suggest that memorization further manifests in forecasting tasks as well.

\subsection{Evidence on the Effects of Scaling}

Our observational results thus far document evidence of memorization manifesting on average within a large sample of model checkpoints. In the experimental study, we found that increasing either training data volume or the lag since a piece of content was last seen decreases memorization. Motivated by these experimental results, our remaining question is whether the model checkpoints we study appear to have ``scaled past memorization,'' and if so, which checkpoints appear to have done so.

To examine the effects of scaling, we begin by assembling an estimate of the pre-training data volume used for each model checkpoint. Given these estimates, we follow the prior literature and define scaling as the ratio of pre-training data volume to the number of active parameters in the model, $D/N_{\mathrm{act}}$. Here, ``active'' is either the total non-embedding parameters in the case of dense models or the subset of non-embedding parameters activated per token in mixture-of-experts models \citep{clark2022unified,fedus2022switch,abnar2025parameters}. For some checkpoints, their providers do not make sufficient information available for us to reliably determine the volume of pre-training data. As a result, the sample of checkpoints studied within our subsequent analyses decreases from 164 to 157.

Throughout the tests in this section, we introduce $\log_2(D/N_{\mathrm{act}})$ into the regressions so that the associated coefficient measures the effect of doubling the scaling ratio, i.e., increasing the training data volume or decreasing model size by a factor of two. The main coefficient of interest is the interaction with $\log_2(D/N_{\mathrm{act}})$. For example, the before-after estimator design becomes

\begin{equation}
\begin{aligned}
A_{fmtc}=\alpha_{cm}+\beta_{\mathrm{BA}}\operatorname{Post}_{tc}+\theta_{\mathrm{BA}}\left[\operatorname{Post}_{tc}\times\log_2\!\left(\frac{D_{mc}}{N_{\mathrm{act},mc}}\right)\right]+\varepsilon_{fmtc}, \\[1em]
\end{aligned}
\label{eq:observational-before-after-scaling}
\end{equation}
where $D_{mc}$ and $N_{\mathrm{act},mc}$ are training tokens and active parameters normalized by their respective cohort-weighted geometric means. All other variables are defined as in Equation~\eqref{eq:observational-before-after}. Cohort $\times$ checkpoint fixed effects absorb differences in baseline accuracy across checkpoints, including the main effect of the scaling ratio.

The main coefficients of interest are $\beta_{\mathrm{BA}}$ and $\theta_{\mathrm{BA}}$, where $\beta_{\mathrm{BA}}$ measures the expected change in accuracy at the cohort's centered scaling ratio. The interaction coefficient, $\theta_{\mathrm{BA}}$, captures the change associated with doubling the scaling ratio. Thus, when $\beta_{\mathrm{BA}}$ is estimated to be negative and $\theta_{\mathrm{BA}}$ is estimated to be positive, one interpretation of the coefficient estimates is that offsetting the memorization through scaling requires $-\beta_{\mathrm{BA}}/\theta_{\mathrm{BA}}$ doublings of the ratio. 

While we adopt this interpretation when reviewing results below, it is worth noting that this is an extrapolation from the centered values and assumes that the cutoff gap shrinks by the same amount with each doubling of the scaling ratio. This relationship may not hold in practice, particularly outside the support of the observed data. In the event that subsequent doublings of training data per parameter yield smaller reductions than the slope estimated, then the number of doublings required to offset the memorization will be greater than these estimates imply.

Table~\ref{tab:training-ratio-high-similarity} presents before-after estimates from Eq.~\ref{eq:observational-before-after-scaling} and staggered DiD estimates for the high-similarity sample of firm press releases and Reuters articles. In the staggered DiD specification for 1LST, the cutoff gaps for press releases and Reuters articles are 2.32\% and 4.15\% absolute while each doubling reduces these gaps by 0.56 and 1.36 percentage points, respectively. The implied offsets require 4.15 and 3.04 doublings, or roughly 17.72 and 8.25 times as much data per parameter.

Table~\ref{tab:training-ratio-economic-relevance} separates the 1LST content into economically relevant and irrelevant. All four Staggered DiD scaling coefficients are positive and significant at the 1\% level. For relevant numbers, each doubling reduces the gaps for press releases and Reuters articles by 0.93\% and 2.09\% absolute, respectively. These point estimates imply that offsetting the memorization requires 1.38 and 1.28 doublings, or about 2.6 and 2.4 times as much data per parameter, respectively.

Table~\ref{tab:ltz-recall-scaling} presents results for the macroeconomically focused tasks from \citet{lopezlira2025memorization}. All three outcomes exhibit significant cutoff gaps. The scaling estimates for daily index closes and U.S. macro indicators imply large increases in scale to offset those gaps. For example, the change in accuracy for U.S. macro indicators around models' cutoffs is 8.78\% absolute, and each doubling reduces it by 0.91\% absolute. Offsetting this gap requires 9.63 doublings, i.e., roughly 792 times as much pre-training data. Daily index closes imply 6.12 doublings, or roughly 69 times as much data. For monthly index returns, the scaling coefficient is insignificant, providing no statistically detectable evidence that scaling mitigates memorization.

Finally, Table~\ref{tab:forecast-scaling} presents results for the forecasting tasks. Across the five tasks, all exhibit highly significant accuracy gaps as estimated via the staggered design. However, only the financial statement task is associated with a statistically significant decrease in memorization from scaling. Specifically, each doubling reduces the cutoff accuracy gap by 0.37\% absolute against a cutoff gap of 1.19\%. This implies 3.24 doublings, or roughly 9.5 times as much data, to offset the gap.

Collectively, these results are consistent with the notion that macroeconomic trends---which appear both explicitly and implicitly in pre-training data at a comparatively higher frequency than outcomes such as firm-specific results---are more strongly memorized such that greater scaling is required to offset the memorization. None the less, some firm-specific outcomes such as headline financial results are also persistently memorized such that substantial scaling is required to offset them, i.e., a nearly 10-fold increase in data.

\section{Conclusion}

In this paper, we examine whether informational look-ahead bias arising from memorization remains material under the current model development paradigm. Through a controlled experiment and an observational study of more than 160 open-weight model checkpoints, we find that memorization persists despite substantial increases in training tokens per parameter.

The controlled experiment reveals a nuanced view of memorization. For both 1B- and 8B-parameter models, memorization of content seen only once during pre-training decays to near zero. However, this effect is highly dependent on exposure timing and frequency. The fitted scaling law indicates that offsetting a doubling of exposure count requires a nearly eight-fold increase in training data volume, without further increasing exposure. Thus, scaling past memorization is more plausible for infrequently exposed content than for information that appears repeatedly during training.

The observational study documents memorization of economically relevant content across firm press releases, Reuters articles, historical market and macroeconomic data, and forecasting tasks. Expected next-token accuracy declines after model knowledge cutoffs. The evidence extends to economically relevant numbers and persists after controlling for general changes in content through a staggered DiD design. Across forecasting tasks, the post-cutoff declines range from approximately 0.1 to 1.4 percentage points. These results suggest that evaluations on historical data can yield overly optimistic estimates of performance.

Increasing training tokens per active parameter mitigates memorization for some outcomes, but does not uniformly eliminate it. Extrapolation of the staggered DiD estimates implies that offsetting the gap for U.S. macro indicators requires 9.63 doublings of this ratio, compared with 3.24 doublings for firm financial statements. With the number of active parameters held fixed, these correspond to roughly 792 and 9.5 times as much pre-training data, respectively. For return forecasting, the scaling interactions are insignificant. The greater persistence of macroeconomic recall is consistent with broad trends receiving more repeated exposure than individual firm results.

Collectively, the results show that memorization depends on training data volume, exposure frequency, and lag since last exposure. Since researchers generally cannot observe these factors, it is prudent to allow for informational look-ahead bias when drawing inferences from samples preceding a model's knowledge cutoff. Further, when look-ahead bias is a concern, i.e., in archival studies, employing models trained on extreme volumes of data per parameter should be considered as a best practice and additional care taken when studying large models trained on comparatively less data per parameter. Given the variation in and persistence of memorization, evaluations on post-cutoff samples and robustness checks around the cutoff remain important none the less.

\bibliographystyle{apalike}
\bibliography{references}

\clearpage
\providecommand{\openaiRatioAppendix}{\ref{app:openai-training-ratios}}
\providecommand{\openaiRatioNote}{Tokens per active parameter for GPT-4 and GPT-4o have not been disclosed by OpenAI and are therefore speculative estimates based on the sources detailed in Appendix~\openaiRatioAppendix.}
\providecommand{\trainingReleasePanelNote}{Panel~(a) shows the largest model by active parameter count in each family and generation at release. \openaiRatioNote}

\begin{figure}[!htbp]
  \centering
  \singlespacing
  \includegraphics[width=\linewidth]{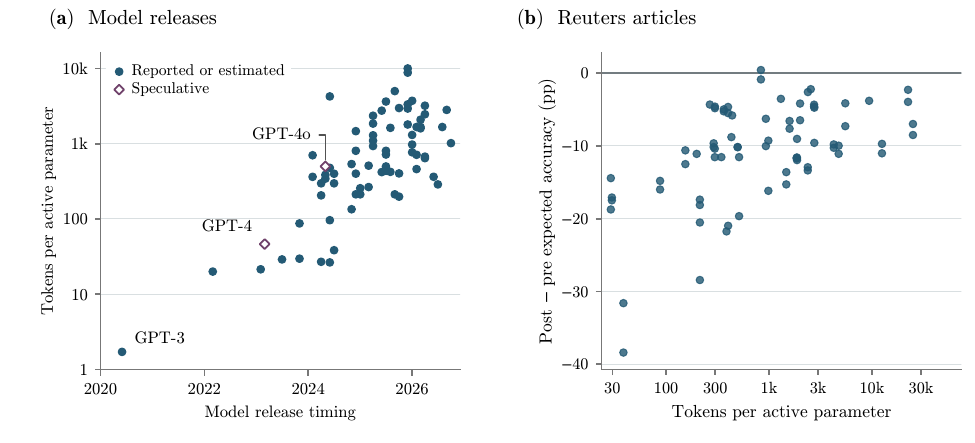}
  \caption{Training tokens per active parameter and expected accuracy on Reuters numerals. \trainingReleasePanelNote{} Panel~(b) uses 914 Reuters articles with cosine similarity of at least 0.99 to content in common pre-training corpora. Each article's score is the mean probability assigned to the least significant token (1LST) of each numeral. Points show the post-cutoff minus pre-cutoff difference in mean article scores for 74 checkpoints with at least 10 articles per period.}
  \label{fig:training-tokens-and-reuters-accuracy-min10}
\end{figure}

\clearpage

\clearpage

\clearpage

\clearpage

\clearpage

\clearpage

\clearpage
\begin{table}[!htbp]\centering\singlespacing
  \caption{Experimental contrasts: Model size, training budget, lag, and repetition}
  \label{tab:experimental-contrasts}
  \begingroup\fontsize{10}{11.2}\selectfont\setlength{\tabcolsep}{4pt}\renewcommand{\arraystretch}{1.02}
  \begin{tabularx}{\linewidth}{@{}>{\raggedright\arraybackslash}Xccc@{}}
    \toprule
    & \shortstack{Reference\\probability} & \shortstack{Probability\\gain} & $\Delta\mathrm{AUC}$ \\
    & (1) & (2) & (3) \\
    \midrule
    \multicolumn{4}{@{}l}{\textbf{Panel A. Model size and training budget}} \\
    Model size: 8B minus 1B & 35.45 & $3.8954^{***}$ & $7.694^{***}$ \\
    &  & (0.1287) & (0.226) \\[1pt]
    Training budget: 500B minus 100B & 43.19 & $-4.8984^{***}$ & $-11.206^{***}$ \\
    &  & (0.0966) & (0.257) \\[1pt]
    \midrule
    \multicolumn{4}{@{}l}{\textbf{Panel B. Lag among single-exposure passages}} \\
    Lag: 75--100B minus 0--25B & 33.42 & $-0.5148^{***}$ & $-6.721^{***}$ \\
    &  & (0.0182) & (0.371) \\[1pt]
    \midrule
    \multicolumn{4}{@{}l}{\textbf{Panel C. Cumulative exposure: Lift over zero insertions}} \\
    \multicolumn{4}{@{}l}{\textit{Across the 500B training trajectory}} \\
    1 insertion & 30.65 & $0.1541^{***}$ & $1.711^{***}$ \\
    &  & (0.0147) & (0.503) \\[1pt]
    2--16 insertions & 31.29 & $0.7660^{***}$ & $8.002^{***}$ \\
    &  & (0.0199) & (0.524) \\[1pt]
    17--64 insertions & 32.36 & $12.9592^{***}$ & $33.434^{***}$ \\
    &  & (0.1570) & (0.635) \\[1pt]
    65+ insertions & 32.98 & $37.5305^{***}$ & $47.132^{***}$ \\
    &  & (0.2423) & (0.236) \\[1pt]
    \multicolumn{4}{@{}l}{\textit{At the 500B endpoint}} \\
    1 insertion & 33.95 & $0.1767^{***}$ & $2.338^{***}$ \\
    &  & (0.0279) & (0.682) \\[1pt]
    2--16 insertions & 33.60 & $1.1870^{***}$ & $10.183^{***}$ \\
    &  & (0.0412) & (0.590) \\[1pt]
    17--64 insertions & 34.28 & $24.6689^{***}$ & $37.193^{***}$ \\
    &  & (0.2831) & (0.647) \\[1pt]
    65+ insertions & 34.06 & $52.1770^{***}$ & $49.868^{***}$ \\
    &  & (0.4837) & (0.041) \\[1pt]
    \bottomrule
  \end{tabularx}\par\endgroup\medskip
  \begin{minipage}{\linewidth}\fontsize{9}{10.3}\selectfont
    \textit{Notes.} This table presents estimates of the gain in correct next-token probability across various experimental contrasts. Gain is defined in Eq.~\ref{eq:experiment-adjusted-accuracy-gain}. $\Delta\mathrm{AUC}$ uses raw Min-K 10\% scores: differences in AUROC in Panels A--B and AUROC minus 0.5 against zero-exposure controls in Panel C. Zero exposure includes pending insertions. Columns share source, size, and checkpoint weights. Parentheses report source-document-clustered standard errors. * $p<0.10$, ** $p<0.05$, *** $p<0.01$.
  \end{minipage}
\end{table}

\clearpage
\begin{table}[!htbp]\centering\singlespacing
  \caption{Probability gain: separately trained endpoints}\label{tab:scaling-endpoint-probability_gain}
  {\small Dependent variable: Baseline-adjusted whole-passage probability gain (percentage points)\par}\smallskip
  \begingroup\small\setlength{\tabcolsep}{5pt}\renewcommand{\arraystretch}{1.04}
  \begin{tabularx}{\linewidth}{@{}>{\raggedright\arraybackslash}X*{4}{c}@{}}
    \toprule
    & \shortstack{Size and\\volume} & \shortstack{Add exposure\\fixed effects} & \shortstack{Add\\lag} & \shortstack{Full\\power law} \\
    & (1) & (2) & (3) & (4) \\
    \midrule
    Log scale, $a$ & $4.1236^{***}$ & $0.3468^{*}$ & $0.5065^{***}$ & $2.1266^{***}$ \\
    & $(0.0315)$ & $(0.1854)$ & $(0.1773)$ & $(0.0372)$ \\
    Model size, $\alpha$ & $0.4598^{***}$ & $0.2876^{***}$ & $0.2880^{***}$ & $0.2581^{***}$ \\
    & $(0.0116)$ & $(0.0110)$ & $(0.0110)$ & $(0.0099)$ \\
    Training volume, $\delta$ & $-0.4221^{***}$ & $-0.2435^{***}$ & $-0.1802^{***}$ & $-0.1594^{***}$ \\
    & $(0.0098)$ & $(0.0063)$ & $(0.0063)$ & $(0.0064)$ \\
    Lag, $\gamma$ &  &  & $-0.1285^{***}$ & $-0.1859^{***}$ \\
    &  &  & $(0.0073)$ & $(0.0089)$ \\
    Exposure count, $\beta$ &  &  &  & $0.4673^{***}$ \\
    &  &  &  & $(0.0065)$ \\
    \midrule
    Observations & 15,292 & 15,292 & 15,292 & 15,292 \\
    Exposure-count fixed effects & No & Yes & Yes & No \\
    $R^2$ & 0.1105 & 0.7714 & 0.7773 & 0.7325 \\
    \midrule
    \multicolumn{5}{@{}l}{\textit{Implied percent change in predicted probability gain}} \\
    Doubling model size & $37.5\%$ & $22.1\%$ & $22.1\%$ & $19.6\%$ \\
    Doubling training volume & $-25.4\%$ & $-15.5\%$ & $-11.7\%$ & $-10.5\%$ \\
    Doubling lag (50B to 100B) &  &  & $-8.4\%$ & $-11.9\%$ \\
    Doubling exposure count &  &  &  & $38.3\%$ \\
    \bottomrule
  \end{tabularx}\endgroup
  \par\medskip
  {\footnotesize\raggedright\textit{Notes.} Equal-weight nonlinear least squares using the same passages at both model sizes and training budgets (100B and 500B tokens). Model size $N$, training volume $D$, and lag $L$ are measured in billions; the full power law is
    \[
      \widehat{G}=e^a N^\alpha D^\delta E^\beta(1+L)^\gamma.
    \]
  Here $\widehat{G}$ is predicted probability gain and $E$ is completed exposure count. Parentheses report source-document-clustered standard errors, including uncertainty in the control baseline; implied changes hold other factors fixed. $^{*}p<.10$, $^{**}p<.05$, $^{***}p<.01$.\par}
\end{table}

\clearpage
\begin{landscape}
\begin{table}[!htbp]\centering\singlespacing
  \caption{Expected next-token accuracy: High-similarity article sample}
  \label{tab:article-familiarity-high-similarity-probability}
  {\small Dependent variable: Expected next-token accuracy (percent)\par}\smallskip
  \begingroup\fontsize{8.5}{9.8}\selectfont\setlength{\tabcolsep}{3pt}\renewcommand{\arraystretch}{1.02}
  \begin{tabularx}{\linewidth}{@{}>{\raggedright\arraybackslash}X*{6}{c}@{}}
    \toprule
    & \multicolumn{2}{c}{\bfseries All text} & \multicolumn{2}{c}{\bfseries Numeric only} & \multicolumn{2}{c}{\bfseries 1LST} \\
    \cmidrule(lr){2-3}\cmidrule(lr){4-5}\cmidrule(lr){6-7}
    & \mbox{Before-after} & \shortstack{Staggered\\DiD} & \mbox{Before-after} & \shortstack{Staggered\\DiD} & \mbox{Before-after} & \shortstack{Staggered\\DiD} \\
    & (1) & (2) & (3) & (4) & (5) & (6) \\
    \midrule
    \multicolumn{7}{@{}l}{\bfseries Panel A. Firm press releases} \\
    Post & $-1.2679^{**}$ &  & $-3.0470^{***}$ &  & $-5.1956^{***}$ &  \\
    & (0.5864) &  & (0.8976) &  & (0.8133) &  \\
    Switching $\times$ Post &  & $-0.5400^{***}$ &  & $-0.7983^{***}$ &  & $-2.8974^{***}$ \\
    &  & (0.1579) &  & (0.2276) &  & (0.3651) \\
    \midrule
    Unique articles & 3,928 & 3,928 & 3,928 & 3,928 & 3,928 & 3,928 \\
    Checkpoints & 131 & 164 & 131 & 164 & 131 & 164 \\
    Observations & 307,575 & 842,506 & 307,575 & 842,506 & 307,575 & 842,506 \\
    Cohort $\times$ firm-month FE & No & Yes & No & Yes & No & Yes \\
    Cohort $\times$ checkpoint-firm FE & No & Yes & No & Yes & No & Yes \\
    \midrule
    \multicolumn{7}{@{}l}{\bfseries Panel B. Reuters articles} \\
    Post & $-1.1647^{**}$ &  & $-4.3293^{***}$ &  & $-9.6293^{***}$ &  \\
    & (0.4660) &  & (1.3184) &  & (1.4260) &  \\
    Switching $\times$ Post &  & $-0.8104^{**}$ &  & $-3.0972^{***}$ &  & $-4.5882^{***}$ \\
    &  & (0.3574) &  & (0.7307) &  & (0.9226) \\
    \midrule
    Unique articles & 914 & 914 & 914 & 914 & 914 & 914 \\
    Checkpoints & 112 & 164 & 112 & 164 & 112 & 164 \\
    Observations & 50,361 & 156,823 & 50,361 & 156,823 & 50,361 & 156,823 \\
    Cohort $\times$ firm-month FE & No & Yes & No & Yes & No & Yes \\
    Cohort $\times$ checkpoint-firm FE & No & Yes & No & Yes & No & Yes \\
    \bottomrule
  \end{tabularx}
  \par\endgroup\medskip
  \begin{minipage}{\linewidth}\fontsize{8}{9.3}\selectfont\textit{Notes.} This table compares recall of article text published before and after model knowledge cutoffs. Expected accuracy is the mean probability (in percent) of the observed next token given the preceding text. The columns cover all text, numeric tokens, and the least significant token (1LST) of each numeral. The sample contains 3,928 firm press releases and 914 Reuters articles with cosine similarity of at least 0.99 to content in common pre-training corpora. The articles are scored by 164 checkpoints. Standard errors are clustered by model checkpoint and firm. Stars denote two-sided $p<0.10$ (*), $p<0.05$ (**), and $p<0.01$ (***).
  \end{minipage}
\end{table}

\end{landscape}

\clearpage
\begin{table}[!htbp]
  \centering
  \singlespacing
  \caption{Memorization by Economic Relevance}
  \label{tab:article-familiarity-high-similarity-1lsd-relevance}
  {\small Dependent variable: Expected next-token accuracy (percent)\par}
  \smallskip

  \begingroup
  \fontsize{8.5}{9.8}\selectfont
  \setlength{\tabcolsep}{3pt}
  \renewcommand{\arraystretch}{1.02}
  \begin{tabularx}{\linewidth}{@{}>{\raggedright\arraybackslash}p{.27\linewidth}*{4}{>{\centering\arraybackslash}X}@{}}
    \toprule
    & \multicolumn{2}{c}{\bfseries Relevant numbers} & \multicolumn{2}{c}{\bfseries Irrelevant numbers} \\
    \cmidrule(lr){2-3}\cmidrule(lr){4-5}
    & \mbox{Before-after} & \shortstack{Staggered\\DiD} & \mbox{Before-after} & \shortstack{Staggered\\DiD} \\
    & (1) & (2) & (3) & (4) \\
    \midrule
    \multicolumn{5}{@{}l}{\bfseries Panel A. Firm press releases} \\
    Post & $-3.3543^{**}$ &  & $-5.8101^{***}$ &  \\
    & (1.2975) &  & (0.8449) &  \\
    Switching $\times$ Post &  & $-1.5658^{**}$ &  & $-3.1935^{***}$ \\
    &  & (0.6699) &  & (0.4127) \\
    \midrule
    Unique articles & 3,549 & 3,549 & 3,549 & 3,549 \\
    Checkpoints & 131 & 164 & 131 & 164 \\
    Observations & 278,025 & 762,627 & 278,025 & 762,627 \\
    Cohort $\times$ firm-month FE & No & Yes & No & Yes \\
    Cohort $\times$ checkpoint-firm FE & No & Yes & No & Yes \\
    \midrule
    \multicolumn{5}{@{}l}{\bfseries Panel B. Reuters articles} \\
    Post & $-12.4243^{***}$ &  & $-10.8622^{***}$ &  \\
    & (2.2113) &  & (1.8804) &  \\
    Switching $\times$ Post &  & $-3.3302^{**}$ &  & $-5.8053^{***}$ \\
    &  & (1.3574) &  & (1.0686) \\
    \midrule
    Unique articles & 837 & 837 & 837 & 837 \\
    Checkpoints & 112 & 164 & 112 & 164 \\
    Observations & 47,614 & 148,084 & 47,614 & 148,084 \\
    Cohort $\times$ firm-month FE & No & Yes & No & Yes \\
    Cohort $\times$ checkpoint-firm FE & No & Yes & No & Yes \\
    \bottomrule
  \end{tabularx}
  \par
  \endgroup
  \medskip

  \begin{minipage}{\linewidth}
    \fontsize{8}{9.3}\selectfont
    \textit{Notes.} This table compares recall of economically relevant and irrelevant numbers in articles published before and after model knowledge cutoffs. Expected accuracy is the mean probability (in percent) of the observed next token given the preceding text. The score uses the least significant token (1LST) of each numeral. Relevant numbers are financial or other substantive quantities. Irrelevant numbers include dates, times, reporting periods, and reference or logistics numbers. The sample contains 3,549 firm press releases and 837 Reuters articles with cosine similarity of at least 0.99 to content in common pre-training corpora. The included articles contain numbers in both groups. Standard errors are clustered by model checkpoint and firm. Stars denote two-sided $p<0.10$ (*), $p<0.05$ (**), and $p<0.01$ (***).
  \end{minipage}
\end{table}

\clearpage
\begin{landscape}
\begin{table}[!htbp]\centering\singlespacing
  \caption{Recall of historical index values and U.S. macroeconomic indicators}\label{tab:ltz-recall}
  {\small Dependent variable: Expected next-token accuracy (percent)\par}\smallskip
  \begingroup\fontsize{9}{10.5}\selectfont\setlength{\tabcolsep}{4pt}\renewcommand{\arraystretch}{1.04}
  \begin{tabularx}{\linewidth}{@{}>{\raggedright\arraybackslash}p{.28\linewidth}*{6}{>{\centering\arraybackslash}X}@{}}
    \toprule
    & \multicolumn{2}{c}{\textbf{Daily index closes}} & \multicolumn{2}{c}{\textbf{Monthly index returns}} & \multicolumn{2}{c}{\textbf{U.S. macro indicators}} \\
    \cmidrule(lr){2-3}\cmidrule(lr){4-5}\cmidrule(lr){6-7}
    & Before-after & Staggered DiD & Before-after & Staggered DiD & Before-after & Staggered DiD \\
    & (1) & (2) & (3) & (4) & (5) & (6) \\
    \midrule
    Post & $-2.5610^{***}$ &  & $-1.2439^{***}$ &  & $-6.1930^{***}$ &  \\
    & (0.6002) &  & (0.2366) &  & (0.6238) &  \\
    Switching $\times$ Post &  & $-4.9532^{**}$ &  & $-5.5876^{***}$ &  & $-8.9344^{**}$ \\
    &  & (2.1961) &  & (1.9080) &  & (4.1016) \\
    \midrule
    Tasks & 3 & 3 & 3 & 3 & 7 & 7 \\
    Checkpoints & 136 & 139 & 136 & 139 & 136 & 139 \\
    Observations & 173,808 & 250,488 & 173,808 & 250,488 & 355,627 & 511,075 \\
    Stack $\times$ reference month FE & No & Yes & No & Yes & No & Yes \\
    Stack $\times$ checkpoint FE & No & Yes & No & Yes & No & Yes \\
    \bottomrule
  \end{tabularx}\par\endgroup\medskip
  \begin{minipage}{\linewidth}\fontsize{8.5}{10}\selectfont
    \textit{Notes.} This table compares recall of historical index values and U.S. macroeconomic indicators before and after model knowledge cutoffs. Expected accuracy is the mean probability (in percent) of the observed next token given the preceding text. The 13 tasks of \citet{lopezlira2025memorization} score the least significant token (1LST) of each answer. The estimation window starts in January 1990 and includes answers available through July 2025. Of 164 scored checkpoints, 136 switch and three qualify as later-cutoff controls. The other 25 fall between the switching and control cutoffs. Standard errors are clustered by model checkpoint. Stars denote two-sided $p<0.10$ (*), $p<0.05$ (**), and $p<0.01$ (***).
  \end{minipage}
\end{table}

\end{landscape}

\clearpage
\begin{landscape}
\begin{table}[!htbp]\centering\singlespacing
  \caption{Forecasting stock returns and reported firm fundamentals}\label{tab:forecast-accuracy}
  {\small Dependent variable: Expected next-token accuracy (percent)\par}\smallskip
  \begingroup\fontsize{8.5}{9.8}\selectfont\setlength{\tabcolsep}{3pt}\renewcommand{\arraystretch}{1.02}
  \begin{tabularx}{\linewidth}{@{}>{\raggedright\arraybackslash}p{.22\linewidth}*{10}{>{\centering\arraybackslash}X}@{}}
    \toprule
    & \multicolumn{2}{c}{} & \multicolumn{4}{c}{\bfseries Reuters articles} & \multicolumn{4}{c}{\bfseries Firm-specific} \\
    \cmidrule(lr){4-7}\cmidrule(lr){8-11}
    & \multicolumn{2}{c}{\bfseries \shortstack{FOMC SPY return\\($-10$ to $+20$ min)}} & \multicolumn{2}{c}{\bfseries \shortstack{Article-session\\raw return}} & \multicolumn{2}{c}{\bfseries 5-day raw return} & \multicolumn{2}{c}{\bfseries \shortstack{Financial\\statements}} & \multicolumn{2}{c}{\bfseries 1-day raw return} \\
    \cmidrule(lr){2-3}\cmidrule(lr){4-5}\cmidrule(lr){6-7}\cmidrule(lr){8-9}\cmidrule(lr){10-11}
    & \mbox{Before-after} & \shortstack{Staggered\\DiD} & \mbox{Before-after} & \shortstack{Staggered\\DiD} & \mbox{Before-after} & \shortstack{Staggered\\DiD} & \mbox{Before-after} & \shortstack{Staggered\\DiD} & \mbox{Before-after} & \shortstack{Staggered\\DiD} \\
    & (1) & (2) & (3) & (4) & (5) & (6) & (7) & (8) & (9) & (10) \\
    \midrule
    Post & $-0.9758^{***}$ &  & $-0.5792^{***}$ &  & $-0.3376^{***}$ &  & $-1.0707^{***}$ &  & $-0.1173^{***}$ &  \\
    & (0.2798) &  & (0.0829) &  & (0.0715) &  & (0.3048) &  & (0.0441) &  \\
    Switching $\times$ Post &  & $-1.1260^{***}$ &  & $-0.4044^{***}$ &  & $-0.2199^{***}$ &  & $-1.3771^{***}$ &  & $-0.1008^{***}$ \\
    &  & (0.2011) &  & (0.0601) &  & (0.0489) &  & (0.2153) &  & (0.0248) \\
    \midrule
    Tasks & 1 & 1 & 1 & 1 & 1 & 1 & 4 & 4 & 1 & 1 \\
    Unique releases, articles, or firm-years & 46 & 46 & 23,853 & 23,853 & 23,837 & 23,837 & 10,905 & 10,905 & 10,610 & 10,610 \\
    Checkpoints & 136 & 164 & 131 & 164 & 131 & 164 & 131 & 164 & 131 & 164 \\
    Observations & 4,499 & 9,006 & 1,863,518 & 3,671,861 & 1,862,612 & 3,668,828 & 2,167,610 & 4,295,568 & 993,322 & 2,676,250 \\
    Stack $\times$ unit-month FE & No & Yes & No & Yes & No & Yes & No & Yes & No & Yes \\
    Stack $\times$ checkpoint-unit FE & No & Yes & No & Yes & No & Yes & No & Yes & No & Yes \\
    \bottomrule
  \end{tabularx}\par\endgroup\medskip
  \begin{minipage}{\linewidth}\fontsize{8}{9.3}\selectfont\textit{Notes.} This table compares accuracy on stock returns and quarterly financial outcomes before and after model knowledge cutoffs. Expected accuracy is the mean probability (in percent) of the observed next token given the preceding text. The before-after estimate compares switching checkpoints before and after their cutoffs. The staggered DiD compares that change with the change for later-cutoff controls. The quarterly financial outcomes are revenue, gross margin, diluted earnings per share, and cost of goods sold. Each staggered sample includes 164 checkpoints. Standard errors are clustered by model checkpoint for FOMC returns and by model checkpoint and firm for the other outcomes. Stars denote two-sided $p<0.10$ (*), $p<0.05$ (**), and $p<0.01$ (***).
  \end{minipage}
\end{table}

\end{landscape}

\begin{ratiotablepage}
\begin{table}[!htbp]\centering\singlespacing
  \caption{Training tokens per active parameter and article familiarity}\label{tab:training-ratio-high-similarity}
  {\small Dependent variable: Expected next-token accuracy (percent)\par}\smallskip
  \begingroup\fontsize{8.5}{9.8}\selectfont\setlength{\tabcolsep}{2.4pt}\renewcommand{\arraystretch}{0.94}
  \begin{tabularx}{\linewidth}{@{}>{\raggedright\arraybackslash}p{2.05in}*{6}{>{\centering\arraybackslash}X}@{}}\toprule
    & \multicolumn{2}{c}{\bfseries All text} & \multicolumn{2}{c}{\bfseries Numeric only} & \multicolumn{2}{c}{\bfseries 1LST} \\
    \cmidrule(lr){2-3}\cmidrule(lr){4-5}\cmidrule(lr){6-7}
    & \mbox{Before-after} & \shortstack{Staggered\\DiD} & \mbox{Before-after} & \shortstack{Staggered\\DiD} & \mbox{Before-after} & \shortstack{Staggered\\DiD} \\
    & (1) & (2) & (3) & (4) & (5) & (6) \\
    \midrule
    \multicolumn{7}{@{}l}{\bfseries Panel A. Firm press releases} \\
    Post & $-1.1883^{**}$ &  & $-2.9876^{***}$ &  & $-4.8469^{***}$ &  \\
    & (0.5765) &  & (0.8578) &  & (0.7605) &  \\
    Post $\times \log_2(D/N_{\mathrm{act}})$ & $0.0902$ &  & $0.1522$ &  & $0.2503$ &  \\
    & (0.1492) &  & (0.1697) &  & (0.1733) &  \\
    Switching $\times$ Post &  & $-0.4701^{***}$ &  & $-0.5576^{**}$ &  & $-2.3155^{***}$ \\
    &  & (0.1530) &  & (0.2292) &  & (0.3513) \\
    Switching $\times$ Post $\times \log_2(D/N_{\mathrm{act}})$ &  & $0.2743^{***}$ &  & $0.3504^{***}$ &  & $0.5583^{***}$ \\
    &  & (0.0841) &  & (0.0815) &  & (0.1374) \\
    \midrule
    Unique articles & 3,928 & 3,928 & 3,928 & 3,928 & 3,928 & 3,928 \\
    Checkpoints & 124 & 157 & 124 & 157 & 124 & 157 \\
    Observations & 295,808 & 830,739 & 295,808 & 830,739 & 295,808 & 830,739 \\
    Cohort $\times$ firm-month FE & No & Yes & No & Yes & No & Yes \\
    Cohort $\times$ checkpoint-firm FE & No & Yes & No & Yes & No & Yes \\
    Later-cutoff controls & No & Yes & No & Yes & No & Yes \\
    \midrule
    \multicolumn{7}{@{}l}{\bfseries Panel B. Reuters articles} \\
    Post & $-1.0650^{**}$ &  & $-3.4521^{**}$ &  & $-9.3641^{***}$ &  \\
    & (0.4783) &  & (1.3760) &  & (1.4892) &  \\
    Post $\times \log_2(D/N_{\mathrm{act}})$ & $0.6668^{***}$ &  & $1.0392^{*}$ &  & $1.1653^{***}$ &  \\
    & (0.2364) &  & (0.5893) &  & (0.4042) &  \\
    Switching $\times$ Post &  & $-0.7504^{**}$ &  & $-2.4737^{***}$ &  & $-4.1470^{***}$ \\
    &  & (0.3654) &  & (0.7059) &  & (0.9068) \\
    Switching $\times$ Post $\times \log_2(D/N_{\mathrm{act}})$ &  & $0.6791^{***}$ &  & $1.1907^{***}$ &  & $1.3625^{***}$ \\
    &  & (0.2212) &  & (0.3870) &  & (0.3719) \\
    \midrule
    Unique articles & 914 & 914 & 914 & 914 & 914 & 914 \\
    Checkpoints & 105 & 157 & 105 & 157 & 105 & 157 \\
    Observations & 48,401 & 154,863 & 48,401 & 154,863 & 48,401 & 154,863 \\
    Cohort $\times$ firm-month FE & No & Yes & No & Yes & No & Yes \\
    Cohort $\times$ checkpoint-firm FE & No & Yes & No & Yes & No & Yes \\
    Later-cutoff controls & No & Yes & No & Yes & No & Yes \\
    \bottomrule
  \end{tabularx}\par\endgroup\medskip
  \begin{minipage}{\linewidth}\fontsize{8}{9.3}\selectfont\textit{Notes.} This table tests whether the change in article recall across model knowledge cutoffs varies with training tokens per active parameter. Expected accuracy is the mean probability (in percent) of the observed next token given the preceding text. The columns cover all text, numeric tokens, and the least significant token (1LST) of each numeral. The sample contains 3,928 firm press releases and 914 Reuters articles with cosine similarity of at least 0.99 to content in common pre-training corpora. The log training ratio is centered among switching checkpoints within each cutoff cohort. Seven switching checkpoints are excluded because their pretraining token counts are unavailable. Standard errors are clustered by model checkpoint and firm. Stars denote two-sided $p<0.10$ (*), $p<0.05$ (**), and $p<0.01$ (***).
  \end{minipage}
\end{table}

\end{ratiotablepage}

\begin{table}[!htbp]\centering\singlespacing
  \caption{Training tokens per active parameter and memorization by economic relevance}\label{tab:training-ratio-economic-relevance}
  {\small Dependent variable: Expected next-token accuracy (percent)\par}\smallskip
  \begingroup\fontsize{9}{11}\selectfont\setlength{\tabcolsep}{3pt}\renewcommand{\arraystretch}{1.02}
  \begin{tabularx}{\linewidth}{@{}>{\raggedright\arraybackslash}p{.30\linewidth}*{4}{>{\centering\arraybackslash}X}@{}}\toprule
    & \multicolumn{2}{c}{\bfseries Relevant numbers} & \multicolumn{2}{c}{\bfseries Irrelevant numbers} \\
    \cmidrule(lr){2-3}\cmidrule(lr){4-5}
    & \mbox{Before-after} & \shortstack{Staggered\\DiD} & \mbox{Before-after} & \shortstack{Staggered\\DiD} \\
    & (1) & (2) & (3) & (4) \\
    \midrule
    \multicolumn{5}{@{}l}{\bfseries Panel A. Firm press releases} \\
    Post & $-3.3606^{**}$ &  & $-5.2083^{***}$ &  \\
    & (1.3121) &  & (0.7957) &  \\
    Post $\times \log_2(D/N_{\mathrm{act}})$ & $0.1353$ &  & $0.2559$ &  \\
    & (0.2830) &  & (0.2359) &  \\
    Switching $\times$ Post &  & $-1.2867^{*}$ &  & $-2.5235^{***}$ \\
    &  & (0.6603) &  & (0.3958) \\
    Switching $\times$ Post $\times \log_2(D/N_{\mathrm{act}})$ &  & $0.9338^{***}$ &  & $0.5049^{***}$ \\
    &  & (0.2313) &  & (0.1386) \\
    \midrule
    Unique articles & 3,549 & 3,549 & 3,549 & 3,549 \\
    Checkpoints & 124 & 157 & 124 & 157 \\
    Observations & 267,434 & 752,036 & 267,434 & 752,036 \\
    Cohort $\times$ firm-month FE & No & Yes & No & Yes \\
    Cohort $\times$ checkpoint-firm FE & No & Yes & No & Yes \\
    Later-cutoff controls & No & Yes & No & Yes \\
    \midrule
    \multicolumn{5}{@{}l}{\bfseries Panel B. Reuters articles} \\
    Post & $-12.4578^{***}$ &  & $-10.6417^{***}$ &  \\
    & (2.4755) &  & (1.8310) &  \\
    Post $\times \log_2(D/N_{\mathrm{act}})$ & $1.7928^{***}$ &  & $0.8170^{***}$ &  \\
    & (0.6202) &  & (0.2299) &  \\
    Switching $\times$ Post &  & $-2.6822^{**}$ &  & $-5.3426^{***}$ \\
    &  & (1.3064) &  & (1.0943) \\
    Switching $\times$ Post $\times \log_2(D/N_{\mathrm{act}})$ &  & $2.0946^{***}$ &  & $1.0703^{***}$ \\
    &  & (0.5382) &  & (0.3180) \\
    \midrule
    Unique articles & 837 & 837 & 837 & 837 \\
    Checkpoints & 105 & 157 & 105 & 157 \\
    Observations & 45,745 & 146,215 & 45,745 & 146,215 \\
    Cohort $\times$ firm-month FE & No & Yes & No & Yes \\
    Cohort $\times$ checkpoint-firm FE & No & Yes & No & Yes \\
    Later-cutoff controls & No & Yes & No & Yes \\
    \bottomrule
  \end{tabularx}
  \par\endgroup\medskip
  \begin{minipage}{\linewidth}\fontsize{8}{9.3}\selectfont\textit{Notes.} This table tests whether the change in recall of economically relevant and irrelevant numbers across model knowledge cutoffs varies with training tokens per active parameter. Expected accuracy is the mean probability (in percent) of the observed next token given the preceding text. The score uses the least significant token (1LST) of each numeral. Relevant numbers are financial or other substantive quantities. Irrelevant numbers include dates, times, reporting periods, and reference or logistics numbers. The sample contains 3,549 firm press releases and 837 Reuters articles with cosine similarity of at least 0.99 to content in common pre-training corpora. The included articles contain numbers in both groups. The log training ratio is centered among switching checkpoints within each cutoff cohort. Seven switching checkpoints are excluded because their pretraining token counts are unavailable. Standard errors are clustered by model checkpoint and firm. Stars denote two-sided $p<0.10$ (*), $p<0.05$ (**), and $p<0.01$ (***).
  \end{minipage}
\end{table}

\clearpage
\begin{landscape}
\begin{table}[!htbp]\centering\singlespacing
  \caption{Training tokens per active parameter and numerical recall}\label{tab:ltz-recall-scaling}
  {\small Dependent variable: Expected next-token accuracy (percent)\par}\smallskip
  \begingroup\fontsize{9}{10.5}\selectfont\setlength{\tabcolsep}{4pt}\renewcommand{\arraystretch}{1.04}
  \begin{tabularx}{\linewidth}{@{}>{\raggedright\arraybackslash}p{.28\linewidth}*{6}{>{\centering\arraybackslash}X}@{}}
    \toprule
    & \multicolumn{2}{c}{\textbf{Daily index closes}} & \multicolumn{2}{c}{\textbf{Monthly index returns}} & \multicolumn{2}{c}{\textbf{U.S. macro indicators}} \\
    \cmidrule(lr){2-3}\cmidrule(lr){4-5}\cmidrule(lr){6-7}
    & Before-after & Staggered DiD & Before-after & Staggered DiD & Before-after & Staggered DiD \\
    & (1) & (2) & (3) & (4) & (5) & (6) \\
    \midrule
    Post & $-3.3719^{***}$ &  & $-1.4948^{***}$ &  & $-6.4536^{***}$ &  \\
    & (1.1626) &  & (0.4517) &  & (0.7091) &  \\
    Post $\times \log_2(D/N_{\mathrm{act}})$ & $0.7101^{***}$ &  & $0.2308^{*}$ &  & $0.9123^{***}$ &  \\
    & (0.2648) &  & (0.1236) &  & (0.2857) &  \\
    Switching $\times$ Post &  & $-4.3441^{*}$ &  & $-4.3095^{***}$ &  & $-8.7840^{**}$ \\
    &  & (2.2792) &  & (1.3477) &  & (3.9736) \\
    Switching $\times$ Post $\times \log_2(D/N_{\mathrm{act}})$ &  & $0.7101^{**}$ &  & $0.2308$ &  & $0.9123^{**}$ \\
    &  & (0.2973) &  & (0.2675) &  & (0.4013) \\
    \midrule
    Tasks & 3 & 3 & 3 & 3 & 7 & 7 \\
    Checkpoints & 129 & 132 & 129 & 132 & 129 & 132 \\
    Observations & 164,862 & 241,542 & 164,862 & 241,542 & 336,853 & 492,301 \\
    Stack $\times$ reference month FE & No & Yes & No & Yes & No & Yes \\
    Stack $\times$ checkpoint FE & No & Yes & No & Yes & No & Yes \\
    \bottomrule
  \end{tabularx}\par\endgroup\medskip
  \begin{minipage}{\linewidth}\fontsize{8.5}{10}\selectfont
    \textit{Notes.} This table tests whether the change in recall of historical index values and U.S. macroeconomic indicators across model knowledge cutoffs varies with training tokens per active parameter. Expected accuracy is the mean probability (in percent) of the observed next token given the preceding text. The 13 tasks of \citet{lopezlira2025memorization} score the least significant token (1LST) of each answer. The estimation window includes answers available through July 2025. The sample includes 129 switching checkpoints with training ratios and three later-cutoff controls. The log training ratio is centered among switching checkpoints within each task and cutoff cohort. Of 164 scored checkpoints, 25 fall between the switching and control cutoffs and seven switchers lack pretraining token counts. Standard errors are clustered by model checkpoint. Stars denote two-sided $p<0.10$ (*), $p<0.05$ (**), and $p<0.01$ (***).
  \end{minipage}
\end{table}

\end{landscape}

\clearpage
\begin{landscape}
\begin{table}[!htbp]\centering\singlespacing
  \caption{Training tokens per active parameter and forecasting accuracy}\label{tab:forecast-scaling}
  {\small Dependent variable: Expected next-token accuracy (percent)\par}\smallskip
  \begingroup\fontsize{8.5}{9.8}\selectfont\setlength{\tabcolsep}{3pt}\renewcommand{\arraystretch}{1.02}
  \begin{tabularx}{\linewidth}{@{}>{\raggedright\arraybackslash}p{.22\linewidth}*{10}{>{\centering\arraybackslash}X}@{}}
    \toprule
    & \multicolumn{2}{c}{} & \multicolumn{4}{c}{\bfseries Reuters articles} & \multicolumn{4}{c}{\bfseries Firm-specific} \\
    \cmidrule(lr){4-7}\cmidrule(lr){8-11}
    & \multicolumn{2}{c}{\bfseries \shortstack{FOMC SPY return\\($-10$ to $+20$ min)}} & \multicolumn{2}{c}{\bfseries \shortstack{Article-session\\raw return}} & \multicolumn{2}{c}{\bfseries 5-day raw return} & \multicolumn{2}{c}{\bfseries \shortstack{Financial\\statements}} & \multicolumn{2}{c}{\bfseries 1-day raw return} \\
    \cmidrule(lr){2-3}\cmidrule(lr){4-5}\cmidrule(lr){6-7}\cmidrule(lr){8-9}\cmidrule(lr){10-11}
    & \mbox{Before-after} & \shortstack{Staggered\\DiD} & \mbox{Before-after} & \shortstack{Staggered\\DiD} & \mbox{Before-after} & \shortstack{Staggered\\DiD} & \mbox{Before-after} & \shortstack{Staggered\\DiD} & \mbox{Before-after} & \shortstack{Staggered\\DiD} \\
    & (1) & (2) & (3) & (4) & (5) & (6) & (7) & (8) & (9) & (10) \\
    \midrule
    Post & $-0.5148^{**}$ &  & $-0.5984^{***}$ &  & $-0.3295^{***}$ &  & $-0.9819^{***}$ &  & $-0.1182^{***}$ &  \\
    & (0.2165) &  & (0.0890) &  & (0.0634) &  & (0.2521) &  & (0.0425) &  \\
    Post $\times \log_2(D/N_{\mathrm{act}})$ & $-0.0188$ &  & $0.0180$ &  & $0.0218$ &  & $0.2529^{***}$ &  & $-0.0090$ &  \\
    & (0.0789) &  & (0.0335) &  & (0.0254) &  & (0.0464) &  & (0.0102) &  \\
    Switching $\times$ Post &  & $-0.7406^{***}$ &  & $-0.4192^{***}$ &  & $-0.1973^{***}$ &  & $-1.1852^{***}$ &  & $-0.1256^{***}$ \\
    &  & (0.1902) &  & (0.0641) &  & (0.0459) &  & (0.2013) &  & (0.0304) \\
    Switching $\times$ Post $\times \log_2(D/N_{\mathrm{act}})$ &  & $-0.0188$ &  & $0.0288$ &  & $0.0270$ &  & $0.3657^{***}$ &  & $-0.0117$ \\
    &  & (0.0662) &  & (0.0276) &  & (0.0172) &  & (0.1054) &  & (0.0153) \\
    \midrule
    Tasks & 1 & 1 & 1 & 1 & 1 & 1 & 4 & 4 & 1 & 1 \\
    Unique releases, articles, or firm-years & 46 & 46 & 23,853 & 23,853 & 23,837 & 23,837 & 10,905 & 10,905 & 10,610 & 10,610 \\
    Checkpoints & 129 & 157 & 124 & 157 & 124 & 157 & 124 & 157 & 124 & 157 \\
    Observations & 4,303 & 8,810 & 1,780,498 & 3,588,841 & 1,779,613 & 3,585,829 & 2,064,731 & 4,192,689 & 946,506 & 2,629,434 \\
    Stack $\times$ unit-month FE & No & Yes & No & Yes & No & Yes & No & Yes & No & Yes \\
    Stack $\times$ checkpoint FE & Yes & Yes & Yes & --- & Yes & --- & Yes & --- & Yes & --- \\
    Stack $\times$ checkpoint-firm FE & --- & --- & No & Yes & No & Yes & No & Yes & No & Yes \\
    \bottomrule
  \end{tabularx}\par\endgroup\medskip
  \begin{minipage}{\linewidth}\fontsize{8}{9.3}\selectfont \textit{Notes.} This table tests whether the change in accuracy on stock returns and quarterly financial outcomes across model knowledge cutoffs varies with training tokens per active parameter. Expected accuracy is the mean probability (in percent) of the observed next token given the preceding text. The before-after estimate compares switching checkpoints before and after their cutoffs. The staggered DiD compares that change with the change for later-cutoff controls. The quarterly financial outcomes are revenue, gross margin, diluted earnings per share, and cost of goods sold. Each staggered sample includes 157 checkpoints. The log training ratio is centered among switching checkpoints within each task and cutoff cohort. Seven switching checkpoints are excluded because their pretraining token counts are unavailable. Standard errors are clustered by model checkpoint for FOMC returns and by model checkpoint and firm for the other outcomes. Stars denote two-sided $p<0.10$ (*), $p<0.05$ (**), and $p<0.01$ (***).
  \end{minipage}
\end{table}

\end{landscape}

\clearpage
\appendix
\counterwithin{table}{section}
\section{Membership Scaling Laws and Alternative Forms and Fits}
\begin{table}[!htbp]\centering\singlespacing
  \caption{Membership detection: separately trained endpoints}\label{tab:scaling-endpoint-membership}
  {\small Dependent variable: Exposed-passage loss-threshold detection indicator (0 or 1)\par}\smallskip
  \begingroup\small\setlength{\tabcolsep}{5pt}\renewcommand{\arraystretch}{1.04}
  \begin{tabularx}{\linewidth}{@{}>{\raggedright\arraybackslash}X*{4}{c}@{}}
    \toprule
    & \shortstack{Size and\\volume} & \shortstack{Add exposure\\fixed effects} & \shortstack{Add\\lag} & \shortstack{Full\\power law} \\
    & (1) & (2) & (3) & (4) \\
    \midrule
    Log scale, $a$ & $2.1894^{***}$ & $1.2510^{***}$ & $1.5106^{***}$ & $1.2323^{***}$ \\
    & $(0.0779)$ & $(0.1117)$ & $(0.1168)$ & $(0.1047)$ \\
    Model size, $\alpha$ & $0.1751^{***}$ & $0.1636^{***}$ & $0.1622^{***}$ & $0.1707^{***}$ \\
    & $(0.0105)$ & $(0.0130)$ & $(0.0132)$ & $(0.0130)$ \\
    Training volume, $\delta$ & $-0.3080^{***}$ & $-0.3117^{***}$ & $-0.1897^{***}$ & $-0.1836^{***}$ \\
    & $(0.0130)$ & $(0.0159)$ & $(0.0194)$ & $(0.0204)$ \\
    Lag, $\gamma$ &  &  & $-0.2501^{***}$ & $-0.2722^{***}$ \\
    &  &  & $(0.0273)$ & $(0.0281)$ \\
    Exposure count, $\beta$ &  &  &  & $0.4593^{***}$ \\
    &  &  &  & $(0.0295)$ \\
    \midrule
    Observations & 15,292 & 15,292 & 15,292 & 15,292 \\
    Exposure-count fixed effects & No & Yes & Yes & No \\
    $R^2$ & 0.0207 & 0.1723 & 0.1822 & 0.1734 \\
    \midrule
    \multicolumn{5}{@{}l}{\textit{Implied percent change in detection odds}} \\
    Doubling model size & $12.9\%$ & $12.0\%$ & $11.9\%$ & $12.6\%$ \\
    Doubling training volume & $-19.2\%$ & $-19.4\%$ & $-12.3\%$ & $-12.0\%$ \\
    Doubling lag (50B to 100B) &  &  & $-15.7\%$ & $-17.0\%$ \\
    Doubling exposure count &  &  &  & $37.5\%$ \\
    \bottomrule
  \end{tabularx}\endgroup
  \par\medskip
  {\footnotesize\raggedright\textit{Notes.} Equal-weight nonlinear least squares using the same passages at both model sizes and training budgets (100B and 500B tokens). Model size $N$, training volume $D$, and lag $L$ are measured in billions; the full power law is
    \[
      \frac{\widehat{q}}{1-\widehat{q}}=e^a N^\alpha D^\delta E^\beta(1+L)^\gamma.
    \]
  Here $\widehat{q}$ is predicted detection probability and $E$ is completed exposure count. Parentheses report source-document-clustered standard errors, including uncertainty in the control baseline; implied changes hold other factors fixed. $^{*}p<.10$, $^{**}p<.05$, $^{***}p<.01$.\par}
\end{table}

\clearpage
\begin{landscape}
\section{Random Article Sample}
\label{app:random_article_sample}
\begin{table}[!htbp]\centering\singlespacing
  \caption{Expected next-token accuracy: Full article sample}
  \label{tab:article-familiarity-full-probability}
  {\small Dependent variable: Expected next-token accuracy (percent)\par}\smallskip
  \begingroup\fontsize{8.5}{9.8}\selectfont\setlength{\tabcolsep}{3pt}\renewcommand{\arraystretch}{1.02}
  \begin{tabularx}{\linewidth}{@{}>{\raggedright\arraybackslash}X*{9}{c}@{}}
    \toprule
    & \multicolumn{3}{c}{\bfseries All text} & \multicolumn{3}{c}{\bfseries Numeric only} & \multicolumn{3}{c}{\bfseries 1LST} \\
    \cmidrule(lr){2-4}\cmidrule(lr){5-7}\cmidrule(lr){8-10}
    & \mbox{Before-after} & \shortstack{Staggered\\DiD} & \shortstack{Staggered DiD\\with coverage} & \mbox{Before-after} & \shortstack{Staggered\\DiD} & \shortstack{Staggered DiD\\with coverage} & \mbox{Before-after} & \shortstack{Staggered\\DiD} & \shortstack{Staggered DiD\\with coverage} \\
    & (1) & (2) & (3) & (4) & (5) & (6) & (7) & (8) & (9) \\
    \midrule
    \multicolumn{10}{@{}l}{\bfseries Panel A. Firm press releases} \\
    Post & $-1.5089^{***}$ &  &  & $-2.8100^{***}$ &  &  & $-3.7787^{***}$ &  &  \\
    & (0.2780) &  &  & (0.3725) &  &  & (0.3811) &  &  \\
    Switching $\times$ Post &  & $-0.5731^{***}$ & $-0.5922^{***}$ &  & $-0.7201^{***}$ & $-0.7086^{***}$ &  & $-2.6897^{***}$ & $-2.9664^{***}$ \\
    &  & (0.1736) & (0.1403) &  & (0.1664) & (0.1762) &  & (0.2638) & (0.2877) \\
    Switching $\times$ Post $\times$ Coverage &  &  & $0.0381$ &  &  & $-0.0230$ &  &  & $0.5512^{*}$ \\
    &  &  & (0.1449) &  &  & (0.1963) &  &  & (0.2857) \\
    \midrule
    Unique articles & 12,000 & 12,000 & 12,000 & 12,000 & 12,000 & 12,000 & 12,000 & 12,000 & 12,000 \\
    Checkpoints & 131 & 164 & 164 & 131 & 164 & 164 & 131 & 164 & 164 \\
    Observations & 1,157,280 & 3,117,193 & 3,117,193 & 1,157,280 & 3,117,193 & 3,117,193 & 1,157,280 & 3,117,193 & 3,117,193 \\
    Cohort $\times$ firm-month FE & No & Yes & Yes & No & Yes & Yes & No & Yes & Yes \\
    Cohort $\times$ checkpoint-firm FE & No & Yes & Yes & No & Yes & Yes & No & Yes & Yes \\
    \midrule
    \multicolumn{10}{@{}l}{\bfseries Panel B. Reuters articles} \\
    Post & $-1.8370^{***}$ &  &  & $-2.2206^{***}$ &  &  & $-2.6445^{***}$ &  &  \\
    & (0.1919) &  &  & (0.3210) &  &  & (0.4291) &  &  \\
    Switching $\times$ Post &  & $-0.6562$ & $-0.8059$ &  & $-0.1572$ & $1.0239^{***}$ &  & $-1.3565^{***}$ & $0.4329$ \\
    &  & (0.5147) & (1.0511) &  & (0.3011) & (0.2731) &  & (0.3480) & (0.4375) \\
    Switching $\times$ Post $\times$ Coverage &  &  & $0.2291$ &  &  & $-1.8075^{***}$ &  &  & $-2.7383^{***}$ \\
    &  &  & (0.8561) &  &  & (0.3957) &  &  & (0.5943) \\
    \midrule
    Unique articles & 24,000 & 24,000 & 24,000 & 24,000 & 24,000 & 24,000 & 24,000 & 24,000 & 24,000 \\
    Checkpoints & 131 & 164 & 164 & 131 & 164 & 164 & 131 & 164 & 164 \\
    Observations & 1,868,870 & 5,047,937 & 5,047,937 & 1,868,870 & 5,047,937 & 5,047,937 & 1,868,870 & 5,047,937 & 5,047,937 \\
    Cohort $\times$ firm-month FE & No & Yes & Yes & No & Yes & Yes & No & Yes & Yes \\
    Cohort $\times$ checkpoint-firm FE & No & Yes & Yes & No & Yes & Yes & No & Yes & Yes \\
    \bottomrule
  \end{tabularx}
  \par\endgroup\medskip
  \begin{minipage}{\linewidth}\fontsize{8}{9.3}\selectfont\textit{Notes.} This table compares recall of article text published before and after model knowledge cutoffs. Expected accuracy is the mean probability (in percent) of the observed next token given the preceding text. The columns cover all text, numeric tokens, and the least significant token (1LST) of each numeral. The random sample contains 12,000 firm press releases and 24,000 Reuters articles. Coverage equals $(d-1)/9$, where $d$ is the firm's 2020--2022 story-count decile within each source's full random sample. The interaction measures the fitted change from the lowest decile (0) to the highest (1). Standard errors are clustered by model checkpoint and firm. Stars denote two-sided $p<0.10$ (*), $p<0.05$ (**), and $p<0.01$ (***).
  \end{minipage}
\end{table}

\end{landscape}

\begin{table}[!htbp]\centering\singlespacing
  \caption{Memorization by Economic Relevance in the random sample}\label{tab:article-familiarity-random-1lsd-relevance}
  {\small Dependent variable: Expected next-token accuracy (percent)\par}\smallskip
  \begingroup\fontsize{9}{11}\selectfont\setlength{\tabcolsep}{2pt}\renewcommand{\arraystretch}{1.02}
  \begin{tabularx}{\linewidth}{@{}>{\raggedright\arraybackslash}p{.28\linewidth}*{2}{>{\hsize=.92\hsize\linewidth=\hsize\centering\arraybackslash}X>{\hsize=.92\hsize\linewidth=\hsize\centering\arraybackslash}X>{\hsize=1.16\hsize\linewidth=\hsize\centering\arraybackslash}X}@{}}\toprule
    & \multicolumn{3}{c}{\bfseries Relevant numbers} & \multicolumn{3}{c}{\bfseries Irrelevant numbers} \\
    \cmidrule(lr){2-4}\cmidrule(lr){5-7}
    & \mbox{Before-after} & \shortstack{Staggered\\DiD} & \shortstack{Staggered DiD\\with coverage} & \mbox{Before-after} & \shortstack{Staggered\\DiD} & \shortstack{Staggered DiD\\with coverage} \\
    & (1) & (2) & (3) & (4) & (5) & (6) \\
    \midrule
    \multicolumn{7}{@{}l}{\bfseries Panel A. Firm press releases} \\
    Post & $-3.4435^{***}$ &  &  & $-4.5039^{***}$ &  &  \\
    & (0.6521) &  &  & (0.4570) &  &  \\
    Switching $\times$ Post &  & $-1.1292^{***}$ & $-0.7300$ &  & $-3.1622^{***}$ & $-3.5975^{***}$ \\
    &  & (0.3950) & (0.5699) &  & (0.2922) & (0.3322) \\
    Switching $\times$ Post $\times$ Coverage &  &  & $-0.7839$ &  &  & $0.8549^{***}$ \\
    &  &  & (0.9217) &  &  & (0.3001) \\
    \midrule
    Unique articles & 10,299 & 10,299 & 10,299 & 10,299 & 10,299 & 10,299 \\
    Checkpoints & 131 & 164 & 164 & 131 & 164 & 164 \\
    Observations & 994,180 & 2,678,479 & 2,678,479 & 994,180 & 2,678,479 & 2,678,479 \\
    Cohort $\times$ firm-month FE & No & Yes & Yes & No & Yes & Yes \\
    Cohort $\times$ checkpoint-firm FE & No & Yes & Yes & No & Yes & Yes \\
    \midrule
    \multicolumn{7}{@{}l}{\bfseries Panel B. Reuters articles} \\
    Post & $-2.9490^{***}$ &  &  & $-4.0818^{***}$ &  &  \\
    & (0.6374) &  &  & (0.7180) &  &  \\
    Switching $\times$ Post &  & $-0.0671$ & $1.9974^{***}$ &  & $-3.3648^{***}$ & $-2.0533^{**}$ \\
    &  & (0.3787) & (0.4885) &  & (0.6070) & (0.8162) \\
    Switching $\times$ Post $\times$ Coverage &  &  & $-3.1920^{***}$ &  &  & $-2.0278^{***}$ \\
    &  &  & (0.7534) &  &  & (0.6016) \\
    \midrule
    Unique articles & 23,521 & 23,521 & 23,521 & 23,521 & 23,521 & 23,521 \\
    Checkpoints & 131 & 164 & 164 & 131 & 164 & 164 \\
    Observations & 1,851,944 & 5,002,320 & 5,002,320 & 1,851,944 & 5,002,320 & 5,002,320 \\
    Cohort $\times$ firm-month FE & No & Yes & Yes & No & Yes & Yes \\
    Cohort $\times$ checkpoint-firm FE & No & Yes & Yes & No & Yes & Yes \\
    \bottomrule
  \end{tabularx}
  \par\endgroup\medskip
  \begin{minipage}{\linewidth}\fontsize{8}{9.3}\selectfont\textit{Notes.} This table compares recall of economically relevant and irrelevant numbers in articles published before and after model knowledge cutoffs. Expected accuracy is the mean probability (in percent) of the observed next token given the preceding text. The score uses the least significant token (1LST) of each numeral. Relevant numbers are financial or other substantive quantities. Irrelevant numbers include dates, times, reporting periods, and reference or logistics numbers. The random sample contains 10,299 firm press releases and 23,521 Reuters articles with numbers in both groups. Coverage equals $(d-1)/9$, where $d$ is the firm's 2020--2022 story-count decile within each source's full random sample. The interaction measures the fitted change from the lowest decile (0) to the highest (1). Standard errors are clustered by model checkpoint and firm. Stars denote two-sided $p<0.10$ (*), $p<0.05$ (**), and $p<0.01$ (***).
  \end{minipage}
\end{table}

\begin{ratiotablepage}
\begin{table}[!htbp]\centering\singlespacing
  \caption{Training tokens per active parameter and article familiarity in the random article sample}\label{tab:training-ratio-random}
  {\small Dependent variable: Expected next-token accuracy (percent)\par}\smallskip
  \begingroup\fontsize{8.5}{9.8}\selectfont\setlength{\tabcolsep}{2.4pt}\renewcommand{\arraystretch}{0.94}
  \begin{tabularx}{\linewidth}{@{}>{\raggedright\arraybackslash}p{2.05in}*{6}{>{\centering\arraybackslash}X}@{}}\toprule
    & \multicolumn{2}{c}{\bfseries All text} & \multicolumn{2}{c}{\bfseries Numeric only} & \multicolumn{2}{c}{\bfseries 1LST} \\
    \cmidrule(lr){2-3}\cmidrule(lr){4-5}\cmidrule(lr){6-7}
    & \mbox{Before-after} & \shortstack{Staggered\\DiD} & \mbox{Before-after} & \shortstack{Staggered\\DiD} & \mbox{Before-after} & \shortstack{Staggered\\DiD} \\
    & (1) & (2) & (3) & (4) & (5) & (6) \\
    \midrule
    \multicolumn{7}{@{}l}{\bfseries Panel A. Firm press releases} \\
    Post & $-1.4190^{***}$ &  & $-2.6742^{***}$ &  & $-3.4315^{***}$ &  \\
    & (0.2774) &  & (0.3911) &  & (0.3778) &  \\
    Post $\times \log_2(D/N_{\mathrm{act}})$ & $0.2300^{***}$ &  & $0.2637^{***}$ &  & $0.3427^{***}$ &  \\
    & (0.0518) &  & (0.0653) &  & (0.0842) &  \\
    Switching $\times$ Post &  & $-0.4611^{***}$ &  & $-0.5175^{***}$ &  & $-2.2018^{***}$ \\
    &  & (0.1691) &  & (0.1600) &  & (0.2535) \\
    Switching $\times$ Post $\times \log_2(D/N_{\mathrm{act}})$ &  & $0.2789^{***}$ &  & $0.2952^{***}$ &  & $0.3951^{***}$ \\
    &  & (0.0589) &  & (0.0666) &  & (0.0951) \\
    \midrule
    Unique articles & 12,000 & 12,000 & 12,000 & 12,000 & 12,000 & 12,000 \\
    Checkpoints & 124 & 157 & 124 & 157 & 124 & 157 \\
    Observations & 1,105,088 & 3,065,001 & 1,105,088 & 3,065,001 & 1,105,088 & 3,065,001 \\
    Cohort $\times$ firm-month FE & No & Yes & No & Yes & No & Yes \\
    Cohort $\times$ checkpoint-firm FE & No & Yes & No & Yes & No & Yes \\
    Later-cutoff controls & No & Yes & No & Yes & No & Yes \\
    \midrule
    \multicolumn{7}{@{}l}{\bfseries Panel B. Reuters articles} \\
    Post & $-1.9591^{***}$ &  & $-2.1459^{***}$ &  & $-2.4674^{***}$ &  \\
    & (0.1791) &  & (0.2969) &  & (0.4230) &  \\
    Post $\times \log_2(D/N_{\mathrm{act}})$ & $0.2472^{***}$ &  & $0.5161^{***}$ &  & $0.4709^{***}$ &  \\
    & (0.0666) &  & (0.0834) &  & (0.1012) &  \\
    Switching $\times$ Post &  & $-0.7054$ &  & $-0.0109$ &  & $-1.1798^{***}$ \\
    &  & (0.5449) &  & (0.2916) &  & (0.3456) \\
    Switching $\times$ Post $\times \log_2(D/N_{\mathrm{act}})$ &  & $0.2677^{***}$ &  & $0.5448^{***}$ &  & $0.4975^{***}$ \\
    &  & (0.0551) &  & (0.0701) &  & (0.0732) \\
    \midrule
    Unique articles & 24,000 & 24,000 & 24,000 & 24,000 & 24,000 & 24,000 \\
    Checkpoints & 124 & 157 & 124 & 157 & 124 & 157 \\
    Observations & 1,785,654 & 4,964,721 & 1,785,654 & 4,964,721 & 1,785,654 & 4,964,721 \\
    Cohort $\times$ firm-month FE & No & Yes & No & Yes & No & Yes \\
    Cohort $\times$ checkpoint-firm FE & No & Yes & No & Yes & No & Yes \\
    Later-cutoff controls & No & Yes & No & Yes & No & Yes \\
    \bottomrule
  \end{tabularx}\par\endgroup\medskip
  \begin{minipage}{\linewidth}\fontsize{8}{9.3}\selectfont\textit{Notes.} This table tests whether the change in article recall across model knowledge cutoffs varies with training tokens per active parameter. Expected accuracy is the mean probability (in percent) of the observed next token given the preceding text. The columns cover all text, numeric tokens, and the least significant token (1LST) of each numeral. The random sample contains 12,000 firm press releases and 24,000 Reuters articles. The log training ratio is centered among switching checkpoints within each cutoff cohort. Seven switching checkpoints are excluded because their pretraining token counts are unavailable. Standard errors are clustered by model checkpoint and firm. Stars denote two-sided $p<0.10$ (*), $p<0.05$ (**), and $p<0.01$ (***).
  \end{minipage}
\end{table}

\end{ratiotablepage}

\clearpage
\begin{table}[!htbp]\centering\singlespacing
  \caption{Training tokens per active parameter and memorization by economic relevance in the random sample}\label{tab:training-ratio-random-economic-relevance}
  {\small Dependent variable: Expected next-token accuracy (percent)\par}\smallskip
  \begingroup\fontsize{9}{11}\selectfont\setlength{\tabcolsep}{3pt}\renewcommand{\arraystretch}{1.02}
  \begin{tabularx}{\linewidth}{@{}>{\raggedright\arraybackslash}p{.30\linewidth}*{4}{>{\centering\arraybackslash}X}@{}}\toprule
    & \multicolumn{2}{c}{\bfseries Relevant numbers} & \multicolumn{2}{c}{\bfseries Irrelevant numbers} \\
    \cmidrule(lr){2-3}\cmidrule(lr){4-5}
    & \mbox{Before-after} & \shortstack{Staggered\\DiD} & \mbox{Before-after} & \shortstack{Staggered\\DiD} \\
    & (1) & (2) & (3) & (4) \\
    \midrule
    \multicolumn{5}{@{}l}{\bfseries Panel A. Firm press releases} \\
    Post & $-3.5170^{***}$ &  & $-4.0025^{***}$ &  \\
    & (0.6203) &  & (0.4520) &  \\
    Post $\times \log_2(D/N_{\mathrm{act}})$ & $0.5742^{***}$ &  & $0.2879^{***}$ &  \\
    & (0.0993) &  & (0.0833) &  \\
    Switching $\times$ Post &  & $-1.0160^{***}$ &  & $-2.6139^{***}$ \\
    &  & (0.3794) &  & (0.2793) \\
    Switching $\times$ Post $\times \log_2(D/N_{\mathrm{act}})$ &  & $0.6695^{***}$ &  & $0.3379^{***}$ \\
    &  & (0.1426) &  & (0.0979) \\
    \midrule
    Unique articles & 10,299 & 10,299 & 10,299 & 10,299 \\
    Checkpoints & 124 & 157 & 124 & 157 \\
    Observations & 949,282 & 2,633,581 & 949,282 & 2,633,581 \\
    Cohort $\times$ firm-month FE & No & Yes & No & Yes \\
    Cohort $\times$ checkpoint-firm FE & No & Yes & No & Yes \\
    Later-cutoff controls & No & Yes & No & Yes \\
    \midrule
    \multicolumn{5}{@{}l}{\bfseries Panel B. Reuters articles} \\
    Post & $-3.0838^{***}$ &  & $-3.4998^{***}$ &  \\
    & (0.5474) &  & (0.7003) &  \\
    Post $\times \log_2(D/N_{\mathrm{act}})$ & $0.4358^{***}$ &  & $0.5353^{***}$ &  \\
    & (0.1496) &  & (0.1291) &  \\
    Switching $\times$ Post &  & $0.0252$ &  & $-3.1040^{***}$ \\
    &  & (0.3770) &  & (0.6343) \\
    Switching $\times$ Post $\times \log_2(D/N_{\mathrm{act}})$ &  & $0.4507^{***}$ &  & $0.5971^{***}$ \\
    &  & (0.0817) &  & (0.1048) \\
    \midrule
    Unique articles & 23,521 & 23,521 & 23,521 & 23,521 \\
    Checkpoints & 124 & 157 & 124 & 157 \\
    Observations & 1,769,463 & 4,919,839 & 1,769,463 & 4,919,839 \\
    Cohort $\times$ firm-month FE & No & Yes & No & Yes \\
    Cohort $\times$ checkpoint-firm FE & No & Yes & No & Yes \\
    Later-cutoff controls & No & Yes & No & Yes \\
    \bottomrule
  \end{tabularx}
  \par\endgroup\medskip
  \begin{minipage}{\linewidth}\fontsize{8}{9.3}\selectfont\textit{Notes.} This table tests whether the change in recall of economically relevant and irrelevant numbers across model knowledge cutoffs varies with training tokens per active parameter. Expected accuracy is the mean probability (in percent) of the observed next token given the preceding text. The score uses the least significant token (1LST) of each numeral. Relevant numbers are financial or other substantive quantities. Irrelevant numbers include dates, times, reporting periods, and reference or logistics numbers. The random sample contains 10,299 firm press releases and 23,521 Reuters articles with numbers in both groups. The log training ratio is centered among switching checkpoints within each cutoff cohort. Seven switching checkpoints are excluded because their pretraining token counts are unavailable. Standard errors are clustered by model checkpoint and firm. Stars denote two-sided $p<0.10$ (*), $p<0.05$ (**), and $p<0.01$ (***).
  \end{minipage}
\end{table}

\begin{ratiotablepage}
\begin{table}[!htbp]\centering\singlespacing
  \caption{Expected next-token accuracy for EDGAR press releases}\label{tab:edgar-press-release-accuracy}
  {\small Dependent variable: Expected next-token accuracy (percent)\par}\smallskip
  \begingroup\fontsize{8.5}{9.8}\selectfont\setlength{\tabcolsep}{3pt}\renewcommand{\arraystretch}{1.02}
  \begin{tabularx}{\linewidth}{@{}>{\raggedright\arraybackslash}X*{10}{c}@{}}
    \toprule
    & \multicolumn{2}{c}{\bfseries All text} & \multicolumn{2}{c}{\bfseries Numeric only} & \multicolumn{2}{c}{\bfseries 1LST} & \multicolumn{2}{c}{\bfseries Relevant numbers} & \multicolumn{2}{c}{\bfseries Irrelevant numbers} \\
    \cmidrule(lr){2-3}\cmidrule(lr){4-5}\cmidrule(lr){6-7}\cmidrule(lr){8-9}\cmidrule(lr){10-11}
    & \mbox{Before-after} & \shortstack{Before-after\\with scaling} & \mbox{Before-after} & \shortstack{Before-after\\with scaling} & \mbox{Before-after} & \shortstack{Before-after\\with scaling} & \mbox{Before-after} & \shortstack{Before-after\\with scaling} & \mbox{Before-after} & \shortstack{Before-after\\with scaling} \\
    & (1) & (2) & (3) & (4) & (5) & (6) & (7) & (8) & (9) & (10) \\
    \midrule
    Post & $-1.3416^{***}$ & $-1.1100^{**}$ & $-2.9022^{***}$ & $-3.2126^{***}$ & $-15.0410^{***}$ & $-15.1231^{***}$ & $-7.6866^{***}$ & $-7.0586^{***}$ & $-8.7940^{***}$ & $-8.7681^{***}$ \\
    & (0.4276) & (0.4366) & (0.9724) & (1.0326) & (0.9369) & (0.9328) & (1.1425) & (1.1338) & (1.4052) & (1.4307) \\
    Post $\times \log_2(D/N_{\mathrm{act}})$ &  & $0.1349$ &  & $-0.4372^{**}$ &  & $-0.0445$ &  & $0.4181^{*}$ &  & $-0.5646^{**}$ \\
    &  & (0.1279) &  & (0.1851) &  & (0.1760) &  & (0.2227) &  & (0.2501) \\
    \midrule
    Unique articles & 6,844 & 6,844 & 6,844 & 6,844 & 6,844 & 6,844 & 5,903 & 5,903 & 5,903 & 5,903 \\
    Checkpoints & 156 & 144 & 156 & 144 & 156 & 144 & 156 & 144 & 156 & 144 \\
    Observations & 1,062,828 & 980,736 & 1,062,828 & 980,736 & 1,062,828 & 980,736 & 917,028 & 846,204 & 917,028 & 846,204 \\
    \bottomrule
  \end{tabularx}
  \par\endgroup\medskip
  \begin{minipage}{\linewidth}\fontsize{8}{9.3}\selectfont\textit{Notes.} This table compares expected next-token accuracy before and after model knowledge cutoffs on a stratified sample of firm press releases filed on SEC EDGAR. The sampling process follows that used to create the random sample from Refinitiv (see Section~\ref{sec:observational-sample-construction}) yielding 298 post-period releases, including 269 with both relevant and irrelevant numbers. Expected accuracy is the mean probability (in percent) of the observed next token given the preceding text. The columns cover all text, numeric tokens, and the least significant token (1LST) of each numeral, with the last two groups splitting 1LST targets by economic relevance. Relevant numbers are financial or other substantive quantities. The scaling specifications require pretraining token counts. Standard errors are clustered by model checkpoint and firm. Stars denote two-sided $p<0.10$ (*), $p<0.05$ (**), and $p<0.01$ (***).
  \end{minipage}
\end{table}

\end{ratiotablepage}

\clearpage
\begin{checkpointtablepage}
  \section{Checkpoint-Specific Before--After Estimates}
  \label{app:checkpoint-estimates}
\newcommand{\checkpointAppendixCount}{194}

  In this section we enumerate the \checkpointAppendixCount{} model checkpoints studied in the paper. Eligibility for specific tests depends on each model checkpoint's knowledge cutoff and/or availability of information on pre-training data volume. For completeness, we tabulate before-after estimates in this section for as many checkpoints as possible. When a checkpoint-outcome estimate is not possible, that specific estimate is omitted.

  \begingroup
  \setlength{\LTleft}{0pt}
  \setlength{\LTright}{0pt}
  \setlength{\LTpre}{0pt}
  \setlength{\LTpost}{0pt}
\begingroup\singlespacing
\makeatletter
\let\checkpoint@caption\LT@makecaption
\def\LT@makecaption#1#2#3{\checkpoint@caption{#1}{\normalsize#2}{\normalsize#3}}
\makeatother
\fontsize{7.5}{9.2}\selectfont\setlength{\tabcolsep}{1.5pt}\renewcommand{\arraystretch}{1.04}
\setlength{\LTcapwidth}{\linewidth}
\begin{longtable}{@{}p{1.92in}*{13}{>{\centering\arraybackslash}p{0.555in}}@{}}
  \caption{Expected next-token accuracy by model checkpoint}\label{tab:checkpoint-appendix}\\
  \multicolumn{14}{c}{\small Dependent variable: Expected next-token accuracy (percent)} \\[\smallskipamount]
  \toprule
  Model repository & \multicolumn{5}{c}{\textbf{Firm Press Releases and Reuters Articles}} & \multicolumn{3}{c}{\textbf{Index and macro recall}} & \multicolumn{5}{c}{\textbf{Forecasting}} \\
  \cmidrule(lr){2-6}\cmidrule(lr){7-9}\cmidrule(lr){10-14}
  & \shortstack{All\\text} & \shortstack{Numeric} & \shortstack{1LST} & \shortstack{Relevant} & \shortstack{Irrelevant} & \shortstack{Daily\\closes} & \shortstack{Monthly\\returns} & \shortstack{U.S.\\macro} & \shortstack{FOMC} & \shortstack{Reuters\\session} & \shortstack{Reuters\\5-day} & \shortstack{Firm\\financials} & \shortstack{Firm\\returns} \\
  & (1) & (2) & (3) & (4) & (5) & (6) & (7) & (8) & (9) & (10) & (11) & (12) & (13) \\
  \midrule
  \endfirsthead
  \multicolumn{14}{@{}l@{}}{\textit{Table \ref{tab:checkpoint-appendix} (continued)}}\\
  \toprule
  Model repository & \multicolumn{5}{c}{\textbf{Firm Press Releases and Reuters Articles}} & \multicolumn{3}{c}{\textbf{Index and macro recall}} & \multicolumn{5}{c}{\textbf{Forecasting}} \\
  \cmidrule(lr){2-6}\cmidrule(lr){7-9}\cmidrule(lr){10-14}
  & \shortstack{All\\text} & \shortstack{Numeric} & \shortstack{1LST} & \shortstack{Relevant} & \shortstack{Irrelevant} & \shortstack{Daily\\closes} & \shortstack{Monthly\\returns} & \shortstack{U.S.\\macro} & \shortstack{FOMC} & \shortstack{Reuters\\session} & \shortstack{Reuters\\5-day} & \shortstack{Firm\\financials} & \shortstack{Firm\\returns} \\
  & (1) & (2) & (3) & (4) & (5) & (6) & (7) & (8) & (9) & (10) & (11) & (12) & (13) \\
  \midrule
  \endhead
  \midrule
  \multicolumn{14}{@{}r@{}}{\textit{Continued on next page}}\\
  \endfoot
  \endlastfoot
  Fraction where $\beta_{\mathrm{BA}} < 0$ & 0.510 & 0.644 & 1.000 & 1.000 & 0.856 & 0.938 & 0.886 & 0.906 & 0.679 & 0.876 & 0.788 & 0.959 & 0.788 \\
  \midrule
  {\fontsize{7.2}{8.4}\selectfont\nolinkurl{01-ai/Yi-34B}} & $-5.482^{\!*\!*\!*}$ & $-2.492^{\!*\!*\!*}$ & $-10.419^{\!*\!*\!*}$ & $-5.984^{\!*\!*\!*}$ & $-14.508^{\!*\!*\!*}$ & $-6.453^{\!*\!*\!*}$ & $-2.725^{\!*\!*\!*}$ & $-9.111^{\!*\!*\!*}$ & $0.046$ & $-0.460^{\!*\!*\!*}$ & $-0.154^{\!*\!*\!*}$ & $-2.837^{\!*\!*\!*}$ & $-0.537^{\!*\!*\!*}$ \\
  {\fontsize{7.2}{8.4}\selectfont\nolinkurl{01-ai/Yi-34B-Chat}} & $-4.737^{\!*\!*\!*}$ & $-1.827^{\!*\!*\!*}$ & $-9.050^{\!*\!*\!*}$ & $-5.592^{\!*\!*\!*}$ & $-12.697^{\!*\!*\!*}$ & $-10.048^{\!*\!*\!*}$ & $-2.616^{\!*\!*\!*}$ & $-16.520^{\!*\!*\!*}$ & $-0.023$ & $-0.631^{\!*\!*\!*}$ & $-0.903^{\!*\!*\!*}$ & $-1.696^{\!*\!*\!*}$ & $-0.027$ \\
  {\fontsize{7.2}{8.4}\selectfont\nolinkurl{01-ai/Yi-6B}} & $-3.360^{\!*\!*\!*}$ & $-0.984^{\!*}$ & $-7.501^{\!*\!*\!*}$ & $-2.635^{\!*\!*\!*}$ & $-12.284^{\!*\!*\!*}$ & $0.071$ & $0.007$ & $-1.020^{\!*\!*\!*}$ & $0.152$ & $-0.737^{\!*\!*\!*}$ & $-0.090^{\!*\!*}$ & $-1.228^{\!*\!*\!*}$ & $-0.299^{\!*\!*\!*}$ \\
  {\fontsize{7.2}{8.4}\selectfont\nolinkurl{01-ai/Yi-6B-Chat}} & $-3.025^{\!*\!*\!*}$ & $-0.684$ & $-6.614^{\!*\!*\!*}$ & $-2.455^{\!*\!*\!*}$ & $-11.015^{\!*\!*\!*}$ & $-0.006$ & $-0.472$ & $-1.783^{\!*\!*}$ & $-0.631^{\!*\!*\!*}$ & $-0.286^{\!*\!*\!*}$ & $-0.307^{\!*\!*\!*}$ & $-0.882^{\!*\!*\!*}$ & $0.005^{\!*\!*}$ \\
  {\fontsize{7.2}{8.4}\selectfont\nolinkurl{01-ai/Yi-9B}} & $-3.738^{\!*\!*\!*}$ & $-1.986^{\!*\!*\!*}$ & $-8.220^{\!*\!*\!*}$ & $-3.500^{\!*\!*\!*}$ & $-13.035^{\!*\!*\!*}$ & $-1.390^{\!*\!*\!*}$ & $-1.233^{\!*\!*\!*}$ & $-2.028^{\!*\!*\!*}$ & $0.345$ & $-1.015^{\!*\!*\!*}$ & $-0.367^{\!*\!*\!*}$ & $-0.905^{\!*\!*\!*}$ & $-0.190^{\!*\!*\!*}$ \\
\end{longtable}
\endgroup

  \endgroup
\end{checkpointtablepage}

\clearpage
\section{Estimated Training Ratios for GPT-4 and GPT-4o}
\label{app:openai-training-ratios}

\noindent\textbf{GPT-4.} In \textit{SemiAnalysis}, \citet{patel2023gpt4} estimate that GPT-4 processed 13 trillion tokens during pretraining, including repeated passes through text and code, and used 280 billion active parameters per token. The ratio is $(13\times10^{12})/(280\times10^9)\approx 46.4$ training tokens per active parameter.

\noindent\textbf{GPT-4o.} We adopt Epoch AI's assumption for GPT-4o inference that one quarter of 400 billion parameters are active per token ($A=100$ billion) \citep{you2025energy}. For training compute, we use $C=3\times10^{25}$ floating-point operations, the arithmetic midpoint of Epoch AI's 10th and 90th percentile estimates of $10^{25}$ and $5\times10^{25}$ \citep{you2025compute}. Applying the approximation of six floating-point operations per parameter per training token \citep[Sec.~2.1]{kaplan2020scaling} to the active count gives $C/(6A)\approx 50$ trillion text-token equivalents, or $500$ per active parameter.

\end{document}